\documentclass{article} 
\usepackage{iclr2027_conference,times}

\usepackage{amsmath,amsfonts,bm}

\def\eqref#1{equation~\ref{#1}}

\def\1{\bm{1}}

\DeclareMathAlphabet{\mathsfit}{\encodingdefault}{\sfdefault}{m}{sl}
\SetMathAlphabet{\mathsfit}{bold}{\encodingdefault}{\sfdefault}{bx}{n}

\newcommand{\softmax}{\mathrm{softmax}}

\usepackage{hyperref}
\usepackage{url}
\usepackage{float}
\usepackage{booktabs}
\usepackage{amsmath}
\usepackage{amssymb}
\usepackage{amsthm}
\usepackage{multirow,makecell}
\usepackage{epsfig}
\usepackage{graphicx}
\usepackage{bbding} 
\usepackage{pifont} 
\usepackage{microtype} 
\usepackage{amsfonts}
\usepackage{soul}
\usepackage{color}
\usepackage[table]{xcolor}
\usepackage{amsmath,amssymb} 
\usepackage{cleveref}
\usepackage{mathrsfs} 
\usepackage{multirow} 
\usepackage{subfigure} 
\usepackage{bbding} 
\usepackage{pifont} 
\usepackage{wrapfig}  
\usepackage{microtype} 
\usepackage{amsfonts} 
\usepackage{array,caption}
\usepackage{xcolor,colortbl}
\usepackage{soul}
\usepackage{microtype}
\usepackage{graphicx}
\floatstyle{ruled}
\newfloat{algorithm}{t}{loa}
\floatname{algorithm}{Algorithm}

\definecolor{tscite}{RGB}{65 105 225}
\definecolor{tslink}{RGB}{205 140 149}
\definecolor{blue1}{RGB}{37,186,241}
\definecolor{orange1}{RGB}{254,135,14}

\let\cite\citep

\title{Towards Unbiased Test-Time Adaptation \\ for Vision–Language Models}

\author{Anonymous authors\\Paper under double-blind review}

\newcommand{\method}{UTA}

\author{Jiuzheng Yang$^{1}$, Shuaifeng Li$^{2}$, Jie Gui$^{1}$ and Xin Gong$^{1}$\\
$^{1}$Southeast University\\
$^{2}$University of Electronic Science and Technology of China\\
\texttt{eason1337@gmail.com} \\
}

\iclrfinalcopy 
\begin{document}
\maketitle
\lhead{Preprint.}

\begin{abstract}
Statistics-based test-time adaptation (TTA) provides an efficient way to adapt vision-language models (VLMs) by summarizing test streams into fixed-size class statistics without backpropagation or instance storage. However, there are two limitations in this paradigm. First, persistent class-wise prediction preferences can repeatedly misallocate incoming features, leading to prediction-biased accumulation in the class states. Second, additive feature aggregation can retain class-shared components, leading to classifier homogenization even under correct class allocation. To address these issues, we propose \textit{\textbf{U}nbiased \textbf{T}est-Time \textbf{A}daptation} (\textbf{\method{}}), which jointly regulates class allocation and classifier construction. Specifically, to mitigate prediction-biased accumulation, a \textit{History-Guided Allocation Debiasing} mechanism is designed to regulate class allocation using historical class responses, thereby reducing allocation errors in the accumulated class states. Furthermore, to alleviate classifier homogenization, we introduce an \textit{Activity-Conditioned Classifier Construction} strategy to reweight accumulated class states according to stream-wide coordinate activity, which limits shared-component dominance and preserves class-specific distinctions. Extensive experiments demonstrate strong adaptation performance across multiple settings while preserving 95\% of zero-shot CLIP throughput on large-scale ImageNet-1K. Moreover, the proposed components can serve as lightweight plug-ins for existing statistics-based TTA methods. 
\end{abstract}
\section{Introduction}
\label{sec:introduction}

Vision-language models (VLMs), such as CLIP~\citep{radford2021clip} and ALIGN~\cite{jia2021align}, have shown strong generalization in numerous perception tasks. Since distribution shifts between pretraining data and the target environment are unavoidable, their performance is typically limited in real-world tasks. Recent studies seek to improve downstream performance by adapting VLMs using a small amount of labeled data~\citep{zhou2022coop,zhou2022cocoop,khattak2023maple,chen2023plot,gao2024clipadapter}.  To reduce reliance on costly annotations, test-time adaptation (TTA) has emerged as a promising alternative that enables VLMs to adjust to distribution shifts using only unlabeled test data~\cite{shu2022tpt,feng2023difftpt,huang2025gsbias,karmanov2024tda}.

Existing TTA methods for VLMs can be grouped according to whether they require test-time backpropagation. The first paradigm relies on backpropagation-based adaptation to fine-tune the text or visual prompt~\citep{shu2022tpt,feng2023difftpt}. However, such methods incur substantial computational overhead from backpropagation at test time, limiting their applicability in resource-constrained settings~\citep{zhang2022tipadapter}. To alleviate this computational burden, prior works have developed backpropagation-free methods, which avoid gradient computation and its associated optimization overhead~\citep{karmanov2024tda,zhang2024boostadapter,zanella2024mta,zhang2025adapt}. However, removing backpropagation does not necessarily ensure fast inference, as repeated forward passes and auxiliary adaptation operations may still incur substantial costs.


To improve this trade-off, a recent family of backpropagation-free methods summarizes the test stream into fixed-size aggregate statistics~\citep{zhou2025bca}, which we refer to as \emph{statistics-based TTA}. Under this paradigm, incoming samples update the aggregate statistics online without retaining their individual features or predictions for later retrieval. Existing approaches instantiate this idea through priors from online predictions~\citep{zhou2025bca}, accumulated feature statistics\mbox{\citep{guan2025sca}}, and confidence-weighted updates of class prototypes~\citep{huang2026pta}. Despite their different formulations, these methods share a common principle: \textit{prediction-derived class allocation determines how incoming features update the class states, from which an adaptive visual classifier is constructed.} Consequently, the resulting visual classifier captures target-specific visual information during online adaptation, complementing the fixed semantics in text classifier.

\begin{figure}[t]
  \centering
  \hspace{-1.2em}
  \begin{minipage}[t]{0.25\linewidth}
    \vspace{0pt}
    \centering
    \includegraphics[width=\linewidth]{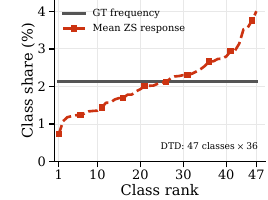}

    {\hspace{0.5em} \small (a) Response mismatch}
  \end{minipage}\hspace{-0.2em}
  \begin{minipage}[t]{0.25\linewidth}
    \vspace{0pt}
    \centering
    \includegraphics[width=\linewidth]{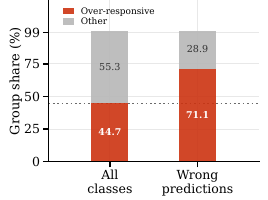}

    {\small (b) Error destinations}
  \end{minipage}\hspace{-0.2em}
  \begin{minipage}[t]{0.25\linewidth}
    \vspace{0pt}
    \centering
    \includegraphics[width=\linewidth]{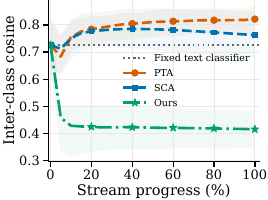}

    {\hspace{0.5em}\small (c) Class homogenization}
  \end{minipage}\hspace{0.1em}
  \begin{minipage}[t]{0.25\linewidth}
    \vspace{0pt}
    \centering
    \includegraphics[width=\linewidth]{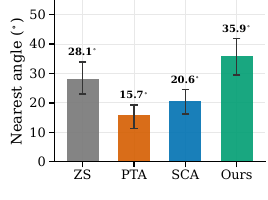}

    {\hspace{0.5em}\small (d) Nearest separation}
  \end{minipage}
    \caption{\textbf{Prediction bias and classifier homogenization.} (a) Mean zero-shot class probabilities and empirical ground-truth class frequencies. All 10 datasets are provided in Appendix~\ref{app:mismatch}. (b) The fraction of high-response classes and the fraction of erroneous predictions assigned to these classes. (c) Mean pairwise similarity between visual-classifier directions for PTA~\citep{huang2026pta} and SCA~\citep{guan2025sca}, and UTA, with the zero-shot text classifier as a reference. (d) Mean nearest-class angle of the final classifier directions. In (c) and (d), \textbf{curves} and \textbf{bars} denote dataset averages, while \textbf{shaded regions} and \textbf{error bars} indicate variation across the ten datasets.}
  \label{fig:1}
\end{figure}

Despite their efficiency, statistics-based methods face challenges in class allocation and classifier construction. First, VLM zero-shot responses can exhibit systematic class-wise bias on target data, as illustrated by the response mismatch and error destinations in Fig.~\ref{fig:1}(a) and (b). When these prediction preferences persist, the induced allocation errors accumulate in class states from which individual sample contributions cannot be selectively recovered and reassigned. Second, correct class allocation alone does not ensure a discriminative visual classifier. Under additive feature aggregation, components shared across classes can persist in the accumulated class states. When shared components dominate the class-dependent contributions, the resulting classifier directions can become less separated. Fig.~\ref{fig:1}(c) and (d) illustrate this geometric effect in the evaluated classifier.

To address these challenges, we propose \textit{\textbf{U}nbiased \textbf{T}est-Time \textbf{A}daptation} (\textbf{\method{}}), which jointly regulates class allocation and visual classifier construction. For prediction-biased accumulation, \textit{History-Guided Allocation Debiasing} is introduced to regulate class allocation. Specifically, we maintain an adaptive regulation signal from historical class responses, adjusting the current prediction before feature allocation. As for classifier homogenization, an \textit{Activity-Conditioned Classifier Construction} strategy is further introduced to reweight the accumulated class states before classifier construction. Stream-wide coordinate activity is tracked independently of class allocation and is used to condition the accumulated states, reducing the influence of highly active coordinates while preserving class-specific distinctions. By combining history-guided allocation debiasing with activity-conditioned state reweighting, our method constructs a more discriminative visual classifier that complements the fixed text classifier with target-specific visual information.


Our contributions are summarized as follows: \textbf{(1)} We identify and empirically analyze prediction-biased accumulation and classifier homogenization as two limitations of statistics-based TTA.
\textbf{(2)} We propose \textit{\textbf{U}nbiased \textbf{T}est-Time \textbf{A}daptation} (\textbf{\method{}}), comprising two lightweight components: History-Guided Allocation Debiasing for regulating prediction-derived class allocation and Activity-Conditioned Classifier Construction for conditioning the visual classifier constructed from accumulated class states. \textbf{(3)} Extensive experiments demonstrate a favorable performance–efficiency trade-off, while both components can also serve as lightweight plug-ins for existing TTA methods.

\section{Related Work}
\label{sec:related-work}

\paragraph{Vision-Language Models.}
Vision-language models learn transferable image-text representations from large-scale pretraining, enabling zero-shot visual recognition~\citep{radford2021clip,jia2021align,zhai2022lit,zhai2023siglip}. To adapt these models to downstream tasks, existing studies explore text prompt learning~\citep{zhou2022coop,zhou2022cocoop,chen2023plot}, multimodal and visually informed prompt learning~\citep{khattak2023maple,xie2025textrefiner}, and feature adaptation through lightweight adapters or few-shot caches~\citep{gao2024clipadapter,zhang2022tipadapter}. Further studies regularize prompt learning to retain pretrained knowledge during adaptation~\citep{yao2023kgcoop,khattak2023promptsrc}. These downstream adaptation methods still rely on labeled examples. Our work instead studies adaptation directly from unlabeled test streams, without requiring task-specific annotations.

\paragraph{Test-Time Adaptation for VLMs.}
Existing TTA methods for VLMs can be broadly divided into backpropagation-based and backpropagation-free approaches. Backpropagation-based approaches optimize learnable parameters, such as prompts and class prototypes, using unlabeled test samples~\citep{shu2022tpt,feng2023difftpt,zhang2024dpe,wang2026LTTA,song2026d2tpt}, at the cost of additional gradient computation. Backpropagation-free approaches instead adapt predictions through instance caching~\citep{karmanov2024tda,zhang2024boostadapter}, multi-view aggregation~\citep{zanella2024mta}, or online distribution estimation~\citep{dai2025freetta,han2025dota}, without backward passes. Beyond computational efficiency, recent work also investigates prediction and feature debiasing~\citep{wu2026dlae,wu2026adte,deng2026panda,luo2026d2o}, memory reliability~\citep{zhang2026a2memory}, and robustness to varying class coverage and non-i.i.d. test streams~\citep{zanella2025stata}. We focus on statistics-based test-time adaptation, a paradigm that maintains fixed-size aggregate statistics rather than per-instance memory. Within this paradigm, BCA~\citep{zhou2025bca} jointly updates class representations and priors, SCA~\citep{guan2025sca} constructs a classifier from accumulated feature statistics, and PTA~\citep{huang2026pta} performs confidence-weighted prototype updates. Our focus is on how prediction-derived class allocation and classifier construction from fixed-size aggregate states contribute to prediction-biased accumulation and classifier homogenization, respectively.
\section{Method}
\label{sec:method}

\subsection{Preliminaries}
\label{sec:problem-setup}
    
\paragraph{Zero-shot CLIP.}
CLIP~\citep{radford2021clip} aligns visual and textual representations through contrastive pretraining. Its visual $\Phi_v$ and text encoder $\Phi_t$ produce unit-normalized representations in a shared $D$-dimensional space $\mathbb{R}^D$. For a $C$-class task, the class names are embedded into prompt templates (e.g., \textit{``a photo of a [class]''}) to generate text classifier $\boldsymbol{e} \in\mathbb{R}^{C\times D}$. Given a test image $\boldsymbol{x}$ in dataset $\mathcal{D}$, let $\boldsymbol{f}=\Phi_v(\boldsymbol{x}) \in\mathbb R^{1\times D}$ denote its visual feature. The zero-shot probability of class \(c\) is:
\begin{equation}
  {p}_c
  =\frac{exp\left(cos(\boldsymbol{f},\boldsymbol{e}_c)/\tau\right)}
  {\sum_{j=1}^{C}exp\left(cos(\boldsymbol{f},\boldsymbol{e}_j)/\tau\right)},
\label{eq:zero-shot-posterior}
\end{equation}
where $\tau$ is the temperature and $cos(\cdot,\cdot)$ is cosine similarity. The prediction is $\hat{y}=\arg\max_c{p}_c$. 

\paragraph{Statistics-based test-time adaptation.}
Statistics-based TTA reduces adaptation overhead by maintaining aggregate statistics~\citep{zhou2025bca,guan2025sca,huang2026pta}. It maintains fixed-size aggregate statistics without retaining individual test samples, features, or predictions for later retrieval. Their class-wise accumulation component follows an allocation-and-aggregation principle: prediction-derived weights determine how each incoming feature updates the class states used for classifier construction. For this class-wise accumulation component, let $\boldsymbol P_t\in\mathbb{R}^{C\times D}$ denote the accumulated class states at test step $t$. A generic state update can be written as:
\begin{equation}
\label{eq:compact-update-template}
\boldsymbol P_t
=
\boldsymbol\Lambda_t\boldsymbol P_{t-1}
+
\boldsymbol A_t\boldsymbol f_t .
\end{equation}
where \(\boldsymbol f_t\) is the current visual feature, \(\boldsymbol A_t\in\mathbb R^{C\times 1}\) is the class-allocation vector, and \(\boldsymbol \Lambda_t\in\mathbb R^{C\times C}\) controls how the previous class states are retained (e.g., Exponential Moving Average, accumulation). Thus, \(\boldsymbol A_t \boldsymbol f_t\) allocates the current feature across class states, while \(\boldsymbol \Lambda_t \boldsymbol P_{t-1}\) carries forward the retained states. Different methods instantiate these terms differently (e.g., row normalization) and may maintain additional statistics to construct the visual classifier from the accumulated class states.
\subsection{Unbiased Test-Time Adaptation}
\begin{figure}[t]
  \centering
  \includegraphics[width=0.96\linewidth]{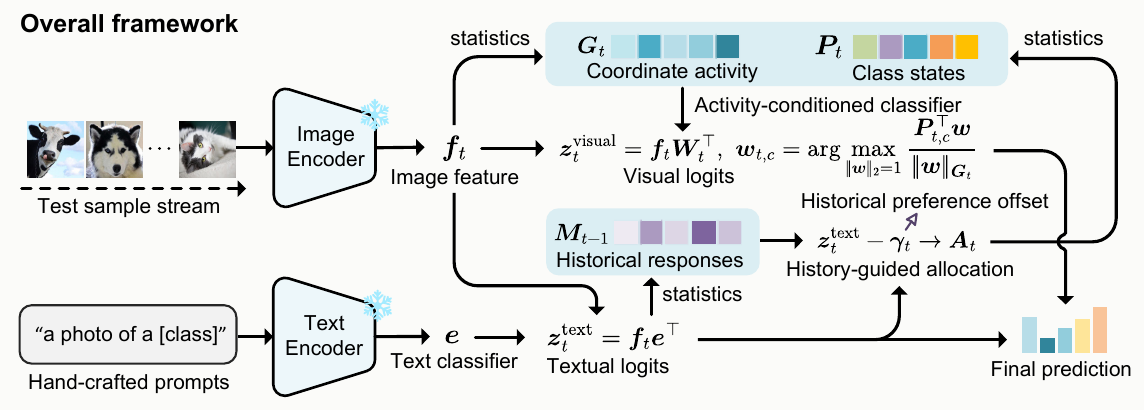}
 \caption{Overview of \textbf{\method{}}. Class allocation is regulated by a historical preference offset, while the visual classifier is constructed from activity-conditioned class states. Visual logits are fused with original textual logits, complementing fixed textual semantics with target-specific visual information.}
  \label{fig:method-overview}
\end{figure}

\paragraph{Overview.}
To address prediction-biased accumulation and classifier homogenization in statistics-based TTA, UTA comprises two complementary components, as illustrated in Fig.~\ref{fig:method-overview}. For class allocation, a class-wise preference offset is derived from historical class responses to regulate class allocation. For discriminative visual classifier construction, the accumulated class states are conditioned on stream-wide coordinate activity to construct the visual classifier.


\paragraph{History-guided Allocation Debiasing (HAD).}
The class-allocation vector $\boldsymbol A_t$ in Eq.~\ref{eq:compact-update-template} determines how the current visual feature updates the class states. Once incorporated, an individual contribution cannot be selectively reassigned from the retained aggregate states alone. Persistent prediction preferences can therefore induce allocation
errors that distort the accumulated class states.

To examine how class-wise prediction preferences affect allocation, for a test sample $x$, let $z_c(x)$ denote the zero-shot logit for class \(c\). We consider the idealized decomposition $z_c(x)=\log p_c^\star(x)+\beta_c$, up to a class-independent additive constant, where $p_c^\star(x)$ is a bias-free reference probability and $\beta_c$ is a sample-independent offset for class \(c\). For classes $c$ and $j$, the score difference is $z_c(x)-z_j(x) =\log[p_c^\star(x)/p_j^\star(x)]+(\beta_c-\beta_j)$. Thus, \(\beta_c-\beta_j\) introduces a sample-independent score advantage between the two classes. This motivates class-wise logit correction before feature aggregation.

Although the latent offsets are unobservable, their effect is reflected in persistent class-wise preferences in the zero-shot probabilities. Motivated by this observation, we maintain a fixed-size adaptive state $\boldsymbol M \in \mathbb{R}^{C}$ to summarize class-wise VLM responses over the test stream. Conceptually, it can be accumulated as $\boldsymbol M_{t}\leftarrow\boldsymbol M_{t-1} +\boldsymbol p_t$, where $\boldsymbol p_t$ denotes the VLM probability vector. At test step \(t\), $\boldsymbol M_{t-1}$ summarizes the responses accumulated from preceding samples, from which we compute:
\begin{equation}
  \boldsymbol\ell_t=\log(1+\boldsymbol M_{t-1}),
\label{eq:exposure-statistics}
\end{equation}
Let $M_{t,c}$ denote the historical state associated with class $c$. For classes $c$ and $j$, $\ell_{t,c}-\ell_{t,j}=\log[(M_{t-1,c}+1)/(M_{t-1,j}+1)]$, which expresses their relative historical response as an additive log difference. Then, the relative historical-response imbalance can be summarized by:
\begin{equation}
  {\boldsymbol\delta}_t
  =\operatorname{arsinh}\left(
    \frac{\boldsymbol\ell_{t}-\operatorname{mean}(\boldsymbol\ell_{t})}
    {\operatorname{std}(\boldsymbol\ell_{t})}\right),
\label{eq:history-correction}
\end{equation}
where the mean and population standard deviation are computed across classes, and the remaining operations are element-wise. Centering and standardization express historical responses relative to their cross-class location and scale, while \(\operatorname{arsinh}\) compresses large standardized deviations.
The resulting response imbalance is applied to the textual zero-shot logits $\boldsymbol z_t^{\mathrm{text}}=\boldsymbol{f}_t \boldsymbol e^\top$ by: 
\begin{equation}
  \boldsymbol\gamma_t=\omega_t{\boldsymbol\delta}_t,
  \qquad
  {\boldsymbol{q}}_t
  =\softmax(\boldsymbol z_t^{\mathrm{text}}-\boldsymbol\gamma_t).
\label{eq:routing-control}
\end{equation}
where $\omega_t=t/(t+C)$ controls the strength of historical regulation and gradually increases its influence as the stream progresses. The corrected response $\boldsymbol q_t$ determines the current class allocation ${\boldsymbol A}_t=\mathcal S_k({\boldsymbol q}_t)$, where $\mathcal S_k$ retains and renormalizes the top $k$ entries. We use $k=1$, corresponding to hard allocation for all experiments. After $\boldsymbol q_t$ is obtained, it is also incorporated into the historical state for subsequent samples: $\boldsymbol M_t=\boldsymbol M_{t-1}+\boldsymbol q_t.$
This recursive update yields an adaptive historical state in which corrected responses from preceding samples regulate subsequent class allocation. {Unlike DLAE~\cite{wu2026dlae}, HAD estimates persistent class bias from the soft prediction vector and regulates class allocation rather than directly calibrating the final prediction logits. It does not use raw noisy top-1 labels to construct the historical bias state. Appendix~\ref{app:dlae} gives the comparison.}

For a nonconstant historical state and $\omega_t>0$, the transformations preserve class ordering: $M_{t-1,c}>M_{t-1,j}$ implies $\gamma_{t,c}>\gamma_{t,j}$. For $\gamma_{t,c}>\gamma_{t,j}$, class $c$ has a strictly higher corrected logit than class $j$ only if $z_{t,c}^{\mathrm{text}}-z_{t,j}^{\mathrm{text}}>\gamma_{t,c}-\gamma_{t,j}$. Thus, a class with a stronger historical response must overcome a larger score difference before receiving another feature.

For an idealized analysis of hard-allocation error, additionally assume
$p_c^\star(x)=\Pr_{\mathcal D}(y=c\mid x)$ and consider a fixed
correction $\gamma$ satisfying
\begin{equation}
    0 \le \gamma_c-\gamma_j \le \beta_c-\beta_j,
    \qquad
    \forall c,j \text{ such that } \beta_c \ge \beta_j.
    \label{eq:hp_correction_condition}
\end{equation}
This condition aligns the correction with the offset ordering without over-correction; $\gamma=\alpha\beta$, with $0\le\alpha\le1$, is a sufficient special case.
Let $\hat y(x)=\arg\max_c z_c(x)$ and $\hat y_\gamma(x)=\arg\max_c[z_c(x)-\gamma_c]$, using the same fixed
class ordering to break ties.
Under Eq.~(\ref{eq:hp_correction_condition}), the corrected selection has a target posterior no smaller than that of the uncorrected selection. Consequently, the hard-allocation error
$\epsilon_{\mathrm{alloc}}(\hat y)
=\Pr_{(x,y)\sim\mathcal D}[\hat y(x)\ne y]$ for any target sample $(x,y)\in \mathcal{D}$ satisfies:
\begin{equation}
    \epsilon_{\mathrm{alloc}}(\hat y_\gamma)
    \le
    \epsilon_{\mathrm{alloc}}(\hat y).
    \label{eq:hp_allocation_risk}
\end{equation}
Proposition 1 in Appendix~\ref{app:theory1} provides the formal proof. The sufficient condition above is not guaranteed for the adaptive correction \(\gamma_t\). This result motivates using historical responses as a control signal for class allocation rather than as a direct estimator of the latent offset \(\beta\) or the target prior. Empirically, HAD improves average hard-allocation accuracy across the ten datasets in Fig.~\ref{fig:mechanism-stream}. 
\paragraph{Activity-Conditioned Classifier Construction (ACC).}
\label{sec:coordinate-activity-conditioning}
Correct class allocation alone does not ensure well-separated classifier directions. To examine classifier construction without allocation errors, consider an oracle that assigns each feature $\boldsymbol f_i$ to its ground-truth class $y_i$. Let $\boldsymbol\mu_t=t^{-1}\sum_{i=1}^{t}\boldsymbol f_i$ denote the observed stream mean after \(t\ge1\) samples. With text-classifier $\boldsymbol e$ initialization, for any class $c$, the oracle class state $\boldsymbol s_{t}^{\mathrm{GT}}$ after \(t\) updates can be decomposed as:
\begin{equation}
  \boldsymbol s_{t,c}^{\mathrm{GT}}
  =\boldsymbol e_c+\sum_{i\le t:y_i=c}\boldsymbol f_i
  =\boldsymbol e_c+N_{t,c}\boldsymbol\mu_t
   +\sum_{i\leq t:y_i=c}(\boldsymbol f_i-\boldsymbol\mu_t),
\label{eq:correct-write-decomposition}
\end{equation}
where $N_{t,c}=\sum_{i=1}^{t}\mathbf1\{y_i=c\}$. This decomposition separates each class state into a fixed text classifier, a count-scaled stream-wide component \(N_{t,c}\mu_t\), and a class-dependent residual. After row normalization, if the shared component dominates the class-specific terms, different class states are driven toward the same stream-wide direction, revealing a source of classifier homogenization even under oracle allocation. This motivates accounting for the anisotropic structure of the target stream when constructing classifier directions, as coordinates that remain highly active throughout the stream can disproportionately influence the accumulated class states.

To obtain a class-agnostic reference for such stream-wide activity, we track the accumulated squared activity of each feature coordinate. The coordinate-activity vector can be defined by $\boldsymbol G_t=\boldsymbol1+\sum_{i=1}^{t}\boldsymbol f_i\odot\boldsymbol f_i$, where $\odot$ denotes element-wise multiplication. The unit baseline keeps every entry positive, while squaring prevents sign cancellation and accumulates the magnitude of activity on each coordinate. The positive activity vector \(\boldsymbol G_t\) defines an activity-weighted norm for classifier construction. Specifically, for any direction \(\boldsymbol w\in\mathbb{R}^D\), this squared norm is
\begin{equation}
  \|\boldsymbol w\|_{\boldsymbol G_t}^{2}
  =\sum_{d=1}^{D}G_{t,d}w_d^2
  =\|\boldsymbol w\|_2^2
   +\sum_{i=1}^{t}\|\boldsymbol w\odot\boldsymbol f_i\|_2^2.
\label{eq:activity-weighted-cost}
\end{equation}
This norm penalizes classifier directions that place more weight on coordinates with high accumulated squared activity. For any nonzero class-state vector \(\boldsymbol s\in\mathbb{R}^D\), we select the unit direction that maximizes its alignment with \(\boldsymbol s\) relative to the activity-weighted norm:
\begin{equation}
  \boldsymbol w^\star
  =\arg\max_{\|\boldsymbol w\|_2=1}
    \frac{\boldsymbol s^\top\boldsymbol w}
         {\|\boldsymbol w\|_{\boldsymbol G_t}}
  =\frac{\boldsymbol s\oslash\boldsymbol G_t}
         {\|\boldsymbol s\oslash\boldsymbol G_t\|_2}.
\label{eq:activity-relative-direction}
\end{equation}
where $\oslash$ denotes element-wise division. The derivation is provided in Appendix~\ref{app:acc-analysis}. By the Cauchy–Schwarz inequality, the maximum is attained at a positive multiple of $s\oslash\boldsymbol G_t$. Coordinates with larger accumulated activity receive smaller scaling factors, while their final contributions remain modulated by the corresponding class-state values. This criterion specifies how a fixed class-state vector is converted into a classifier direction. Using the allocation ${\boldsymbol A}_t=\mathcal S_k({\boldsymbol q}_t)$, we initialize the class states with the text classifier $\boldsymbol P_0=\boldsymbol{e}$, and set $\boldsymbol G_0=\boldsymbol 1$. The two states are updated as
\begin{equation}
  \boldsymbol{P}_t=\boldsymbol{P}_{t-1}
  +{\boldsymbol A}_t\boldsymbol{f}_t,
  \qquad
  \boldsymbol{G}_t=\boldsymbol{G}_{t-1}+\boldsymbol{f}_t\odot\boldsymbol{f}_t,
\label{eq:pg-statistics}
\end{equation}
Here, $\boldsymbol P_t$ stores the accumulated class states under corrected class allocation, whereas $\boldsymbol G_t$ tracks coordinate-wise squared activity without using class-allocation weights. Since the update of $\boldsymbol G_t$ does not use $\boldsymbol A_t$, allocation errors do not directly affect the coordinate-activity reference. Let \(\boldsymbol P_{t,c}\) denote the accumulated state of class \(c\), applying $\boldsymbol{s}=\boldsymbol{P}_{t,c}$ to Eq.~\ref{eq:activity-relative-direction} gives the classifier direction $\boldsymbol{w}_{t,c}$:
\begin{equation}
  \boldsymbol{w}_{t,c}
  =\frac{\boldsymbol{P}_{t,c}\oslash\boldsymbol{G}_t}
          {\|\boldsymbol{P}_{t,c}\oslash\boldsymbol{G}_t\|_2}.
\label{eq:row-normalized-readout}
\end{equation}
Stacking the normalized class directions \(w_{t,c}\) row-wise yields the conditioned visual classifier \(\boldsymbol{W}_t=[\boldsymbol{w}_{t,1},\ldots,\boldsymbol{w}_{t,C}]^\top\in\mathbb{R}^{C\times D}\). Thus, ACC determines how the accumulated class states form the visual classifier, complementing HAD's correction of the logits used for class allocation.
\paragraph{Prediction.}
The ACC-conditioned classifier produces the visual logits $\boldsymbol z_t^{\mathrm{visual}} =\boldsymbol f_t \boldsymbol{W}_t^\top$. Finally, the visual logits are then fused with the original textual zero-shot logits $\boldsymbol z_t^{\mathrm{text}}$ by:
\begin{equation}
  \boldsymbol z_t^{\mathrm{UTA}}
  =\boldsymbol z_t^{\mathrm{text}}+\boldsymbol z_t^{\mathrm{visual}}.
\label{eq:final-logits}
\end{equation}
This fusion combines the fixed original textual logits with target-specific visual information. {We use equal fusion as a parameter-free choice, Appendix~\ref{app:fusion} analyzed the different fusion strategies.} The final prediction is $\hat y_t=\arg\max_c z_{t,c}^{\mathrm{UTA}}$.
Appendix~\ref{app:pseudocode} summarizes the online procedure.

\begin{table}[t]
  \caption{Results on cross-dataset generalization using ViT-B/16~\cite{dosovitskiy2021vit} as the backbone. For a fair comparison, we adopt the prompt templates described in the original CLIP~\citep{radford2021clip}, where $\dagger$ denotes results reproduced using the officially released code.}
  \label{tab:cross-dataset}
  \centering
  \fontsize{8}{9}\selectfont
  \setlength{\tabcolsep}{3.2pt}
  \begin{tabular}{lcccccccccccc}
    \toprule
    Method & Flowers & DTD & Pets & Cars & UCF & Cal. & Food & SUN & Air. & Euro. & Avg. \\
    \midrule
    CLIP$^{\dagger}$~\citep{radford2021clip}
      & 70.73 & 44.09 & 89.07 & 66.21 & 67.54 & 93.91 & 85.90 & 66.31 & 24.72 & 48.21 & 65.67 \\
    \midrule
    \noalign{\vskip -1.5pt}
    \multicolumn{12}{c}{\textit{Backpropagation-Based Test-Time Adaptation}} \\[-1.5pt]
    \midrule
    TPT~\citep{shu2022tpt}
      & 68.98 & 47.75 & 87.79 & 68.50 & 68.04 & 94.16 & 84.67 & 65.50 & 24.78 & 42.44 & 65.26 \\
    DiffTPT~\citep{feng2023difftpt}
      & 70.10 & 47.00 & 88.22 & 67.01 & 62.67 & 92.49 & 87.23 & 65.74 & 25.60 & 43.13 & 64.92 \\
    HisTPT~\citep{zhang2024histpt}
      & 71.20 & 48.90 & 89.10 & 69.20 & 70.10 & 94.50 & 89.30 & 67.20 & 26.90 & 49.70 & 67.61 \\
    GS-Bias~\citep{huang2025gsbias}
      & 71.94 & 46.10 & 90.38 & 67.33 & 67.59 & 94.60 & 86.09 & 67.40 & 26.49 & 52.42 & 67.03 \\
    DLAE$^{\dagger}$~\citep{wu2026dlae}
      & 73.37 & 49.82 & 90.87 & 69.69 & 73.75 & 94.65 & 87.17 & 68.70 & 28.23 & 61.52 & 69.78 \\
    \midrule
    \noalign{\vskip -1.5pt}
    \multicolumn{12}{c}{\textit{Backpropagation-Free Test-Time Adaptation}} \\[-1.5pt]
    \midrule
    MTA$^{\dagger}$~\citep{zanella2024mta}
      & 71.58 & 45.09 & 89.37 & 68.37 & 69.50 & 94.44 & \textbf{87.06} & 67.78 & 26.91 & 47.49 & 66.76 \\
    TDA$^{\dagger}$~\citep{karmanov2024tda}
      & 71.21 & 44.86 & 89.67 & 67.43 & 70.55 & 94.08 & 86.14 & 67.84 & 25.32 & 61.75 & 67.89 \\
    TCA$^{\dagger}$~\citep{wang2025tca}
      & 73.08 & 44.03 & 89.07 & 65.54 & 69.28 & 93.87 & 84.61 & 67.03 & 24.51 & \textbf{66.63} & 67.77 \\
    ADAPT$^{\dagger}$~\citep{zhang2025adapt}
      & 73.04 & 47.04 & 91.36 & 69.01 & 70.63 & 93.23 & 85.56 & 69.08 & 24.93 & 64.41 & 68.83 \\
    \midrule
    BCA$^{\dagger}$~\citep{zhou2025bca}
      & 70.44 & 44.21 & 88.85 & 66.32 & 67.88 & 93.96 & 85.92 & 66.50 & 25.20 & 49.57 & 65.89 \\
    SCA$^{\dagger}$~\citep{guan2025sca}
      & 74.26 & 48.40 & 90.11 & 67.72 & 71.11 & 93.75 & 86.06 & 68.96 & 25.14 & 49.58 & 67.51 \\
    PTA$^{\dagger}$~\citep{huang2026pta}
      & \textbf{74.91} & 47.22 & 91.33 & 68.65 & 73.22 & \textbf{94.65} & 86.34 & 69.12 & 25.77 & 61.36 & 69.26 \\
    \textbf{\method{}}
      & 74.42 & \textbf{49.23} & \textbf{92.07} & \textbf{70.51} & \textbf{75.68} & 94.24 & 86.79 & \textbf{70.93} & \textbf{27.03} & 65.64 & \textbf{70.66} \\
    \bottomrule
  \end{tabular}%
\end{table}

\section{Experiments}
\label{sec:experiments}
\paragraph{Datasets.}
We evaluate \method{} on 15 image classification datasets and
4 corrupted point cloud benchmarks, assessing its effectiveness
across both image and point cloud modalities.

For image classification, we consider ImageNet-1K
~\citep{deng2009imagenet,russakovsky2015ilsvrc},
10 cross-dataset benchmarks, and 4 out-of-distribution (OOD)
benchmarks.
The cross-dataset evaluation covers diverse recognition tasks
using Caltech101~\citep{feifei2004caltech101},
OxfordPets~\citep{parkhi2012pets},
Flowers102~\citep{nilsback2008flowers},
StanfordCars~\citep{krause2013cars},
FGVC-Aircraft~\citep{maji2013aircraft},
Food101~\citep{bossard2014food101},
SUN397~\citep{xiao2010sun397},
\mbox{DTD~\citep{cimpoi2014dtd},}
EuroSAT~\citep{helber2019eurosat},
and UCF101~\citep{soomro2012ucf101}.
To assess robustness to distribution shifts, we additionally
evaluate on ImageNet-V2~\citep{recht2019imagenetv2},
ImageNet-Sketch~\citep{wang2019sketch},
ImageNet-A~\citep{hendrycks2021imageneta},
and ImageNet-R~\citep{hendrycks2021imagenetr},
with the original ImageNet-1K validation set serving as
the in-distribution reference.

For point cloud evaluation, we follow~\cite{huang2026pta}, adopt the protocol of
Point-Cache~\citep{sun2025pointcache} and use
ModelNet-C~\citep{ren2022modelnetc}, together with corrupted
versions of three ScanObjectNN variants~\citep{uy2019scanobjectnn}.
The corruption protocol comprises seven operations:
rotation, scaling, jittering, global and local outlier injection,
and global and local point removal.

\paragraph{Implementation details.}
For fair comparison, we follow the experimental settings of~\cite{shu2022tpt,karmanov2024tda}. We use CLIP~\cite{radford2021clip} for image recognition, with ViT-B/16~\cite{dosovitskiy2021vit} as the visual encoder. The batch size is set to 1 to satisfy online processing requirements. For textual prompts, we follow prior work~\cite{huang2026pta} and adopt the ensemble prompting strategy described in the original CLIP, without generating prompts with a large language model (LLM) for a fair comparison. 


\begin{table}[t]
  \caption{Results on ImageNet and OOD generalization using ViT-B/16 as the backbone. Average and OOD Average denote the mean accuracy over 5 datasets and the 4 OOD datasets, respectively.}
  \label{tab:ood-generalization}
  \centering
  \fontsize{8}{8.5}\selectfont
  \setlength{\tabcolsep}{0.9pt}
  \begin{tabular}{lccccccc}
    \toprule
    Method & ImageNet & ImageNet-A & ImageNet-V2 & ImageNet-R & ImageNet-S & Average & OOD Average \\
    \midrule
    CLIP~\citep{radford2021clip}
      & 66.73 & 47.87 & 60.86 & 73.98 & 46.09 & 59.11 & 57.20 \\
    \midrule
    \noalign{\vskip -1.5pt}
    \multicolumn{8}{c}{\textit{Backpropagation-Based Test-Time Adaptation}} \\[-1.5pt]
    \midrule
    TPT~\citep{shu2022tpt}
      & 68.98 & 54.77 & 63.45 & 77.06 & 47.94 & 62.44 & 60.81 \\
    DiffTPT~\citep{feng2023difftpt}
      & 70.30 & 55.68 & 65.10 & 75.00 & 46.80 & 62.58 & 60.65 \\
    DPE~\citep{zhang2024dpe}
      & 71.91 & 59.63 & 65.44 & 80.40 & 52.26 & 65.93 & 64.43 \\
    GS-Bias~\citep{huang2025gsbias}
      & 70.57 & 56.61 & 64.62 & 80.49 & 50.33 & 64.52 & 63.01 \\    DLAE$^{\dagger}$~\citep{wu2026dlae}
      & 71.34 & 63.25 & 65.20 & 79.94 & 52.32 & 66.41 & 65.18 \\
    \midrule
    \noalign{\vskip -1.5pt}
    \multicolumn{8}{c}{\textit{Backpropagation-Free Test-Time Adaptation}} \\[-1.5pt]
    \midrule
    MTA~\citep{zanella2024mta}
      & 70.08 & 58.06 & 64.24 & 78.33 & 49.61 & 64.06 & 62.56 \\
    TDA~\citep{karmanov2024tda}
      & 69.51 & 60.11 & 64.67 & 80.24 & 50.54 & 65.01 & 63.89 \\
    ADAPT~\citep{zhang2025adapt}
      & 70.55 & 60.87 & 64.44 & \textbf{80.85} & 51.49 & 65.64 & 64.41 \\
    \midrule
    BCA$^{\dagger}$~\citep{zhou2025bca}
      & 68.87 & 59.91 & 64.30 & 80.44 & 49.80 & 64.66 & 63.61 \\
    SCA$^{\dagger}$~\citep{guan2025sca}
      & 70.20 & \textbf{61.01} & 63.92 & 80.80 & 51.15 & 65.42 & 64.22 \\
    PTA$^{\dagger}$~\citep{huang2026pta}
      & 70.20 & 60.53 & 64.63 & 80.14 & 50.54 & 65.21 & 63.96 \\
    \textbf{\method{}}
      & \textbf{71.39} & 60.96 & \textbf{65.12} & 80.19 & \textbf{52.98} & \textbf{66.13} & \textbf{64.81} \\
    \bottomrule
  \end{tabular}%
\end{table}

\subsection{Comparison with state-of-the-art methods}
\paragraph{Baselines.}
To evaluate the effectiveness of \method{}, we compare it with zero-shot CLIP~\citep{radford2021clip} and 13 TTA methods, divided into two categories. The first includes six backpropagation-based methods: TPT~\citep{shu2022tpt}, DiffTPT~\citep{feng2023difftpt}, DPE~\citep{zhang2024dpe}, HisTPT~\citep{zhang2024histpt}, GS-Bias~\citep{huang2025gsbias}, and DLAE~\citep{wu2026dlae}. The second includes seven backpropagation-free methods: MTA~\citep{zanella2024mta}, TDA~\citep{karmanov2024tda}, TCA~\citep{wang2025tca}, ADAPT~\citep{zhang2025adapt}, BCA~\citep{zhou2025bca}, SCA~\citep{guan2025sca}, and PTA~\citep{huang2026pta}. Among them, BCA, SCA, and PTA are statistics-based methods and offer the most directly comparable baselines to our method.

\begin{table}[t]
  \caption{Results of recognition accuracy on ModelNet-C~\citep{ren2022modelnetc} and 3 corrupted variants of ScanObjectNN-C~\citep{uy2019scanobjectnn}, following the protocol of PTA~\citep{huang2026pta}. }
  \label{tab:pointcloud-robustness}
  \centering
  \fontsize{8}{8}\selectfont
  \setlength{\tabcolsep}{4pt}
    \renewcommand{\arraystretch}{0.9}
  \begin{tabular}{lcccccccc}
    \toprule
    Method & Add Global & Add Local & Drop Global & Drop Local & Rotate & Scale & Jitter & Avg. \\
    \midrule
    \noalign{\vskip -1.5pt}
    \multicolumn{9}{c}{\textit{ModelNet-C}} \\
    [-1.5pt]
    \midrule
    ULIP$^{\dagger}$~\citep{xue2023ulip} & 33.83 & 43.76 & 54.70 & 50.78 & 55.27 & 50.65 & 43.99 & 47.57 \\
    Point-Cache~\citep{sun2025pointcache} & 46.15 & 47.85 & 59.16 & 56.00 & 61.47 & 55.35 & 49.92 & 53.70 \\
    PTA~\citep{huang2026pta} & 48.78 & 51.17 & 61.54 & 56.69 & 61.42 & 56.44 & 49.88 & 55.13 \\
    \textbf{\method{}}  & \textbf{50.18} & \textbf{51.53} & \textbf{62.29} & \textbf{58.00} & \textbf{61.56} & \textbf{56.86} & 49.35 & \textbf{55.68} \\
    \midrule
    \noalign{\vskip -1.5pt}
    \multicolumn{9}{c}{\textit{ScanObjectNN-C (OBJ-ONLY)}} \\[-1.5pt]
    \midrule
    ULIP$^{\dagger}$~\citep{xue2023ulip} & 31.50 & 34.94 & 51.12 & 39.19 & 48.59 & 44.18 & 36.55 & 40.87 \\
    Point-Cache~\citep{sun2025pointcache} & 32.01 & 38.04 & 54.56 & 45.27 & 50.95 & 45.96 & 39.24 & 43.72 \\
    PTA~\citep{huang2026pta} & 34.76 & 39.76 & 53.53 & 45.78 & \textbf{51.81} & 46.47 & \textbf{39.59} & 44.53 \\
    \textbf{\method{}}  & \textbf{35.92} & \textbf{40.10} & \textbf{55.02} & \textbf{47.68} & 50.89 & \textbf{47.73} & 38.27 & \textbf{45.09} \\
    \midrule
    \noalign{\vskip -1.5pt}
    \multicolumn{9}{c}{\textit{ScanObjectNN-C (OBJ-BG)}} \\ [-1.5pt]
    \midrule

    ULIP$^{\dagger}$~\citep{xue2023ulip} & 26.45 & 27.77 & 45.78 & 34.42 & 41.02 & 39.01 & 30.06 & 34.93 \\
    Point-Cache~\citep{sun2025pointcache} & 28.23 & 30.12 & 48.71 & 40.45 & 43.55 & 40.28 & \textbf{34.42} & 37.97 \\
    PTA~\citep{huang2026pta} & \textbf{32.36} & 30.98 & \textbf{52.15} & 42.00 & 48.53 & 46.64 & 32.19 & 40.69 \\
    \textbf{\method{}}  & 32.07 & \textbf{33.22} & \textbf{52.15} & \textbf{43.66} & \textbf{49.34} & \textbf{47.05} & 32.76 & \textbf{41.46} \\
    \midrule
    \noalign{\vskip -1.5pt}
    \multicolumn{9}{c}{\textit{ScanObjectNN-C (hardest)}} \\[-1.5pt]
    \midrule
    ULIP$^{\dagger}$~\citep{xue2023ulip} & 19.21 & 18.52 & 30.92 & 23.99 & 27.19 & 26.49 & 21.46 & 23.97 \\
    Point-Cache~\citep{sun2025pointcache} & 23.46 & 22.69 & 34.70 & 31.75 & 33.00 & 28.28 & \textbf{25.05} & 28.42 \\
    PTA~\citep{huang2026pta} & 24.18 & 22.07 & 38.41 & \textbf{32.51} & 34.21 & \textbf{30.78} & 23.63 & 29.40 \\
    \textbf{\method{}}  & \textbf{27.17} & \textbf{25.49} & \textbf{38.43} & 32.47 & \textbf{34.92} & 30.62 & 24.46 & \textbf{30.51} \\
    \bottomrule
  \end{tabular}
\end{table}

\paragraph{Cross-dataset generalization.}
As shown in Table~\ref{tab:cross-dataset}, \method{} achieves
the highest average accuracy of \textbf{70.66\%} among all
compared methods, improving over zero-shot CLIP by \textbf{4.99}\%.
Compared with the statistics-based methods BCA, SCA, and PTA,
the average gains are \textbf{4.77}\%, \textbf{3.15}\%, and
\textbf{1.40}\% respectively.
Among the backpropagation-free methods, \method{} achieves
the best accuracy on six of the ten datasets.
These results demonstrate the effectiveness of \method{}
across diverse recognition tasks and its improvement over
existing statistics-based adaptation methods.

\paragraph{Out-of-distribution generalization.}
We further evaluate \method{} on ImageNet and four OOD
benchmarks. As reported in Table~\ref{tab:ood-generalization}, \method{} achieves \textbf{71.39}\% accuracy on ImageNet, a \textbf{64.81\%} OOD average,
and a \textbf{66.13\%} average across all five datasets.
Among the backpropagation-free methods, \method{} obtains
the highest overall and OOD averages. These results show that its performance gains extend beyond cross-dataset recognition to shifted test distributions.

\begin{table}[t]
  \caption{{Long-tailed stream generalization on the ten cross-dataset benchmarks using ViT-B/16 as the backbone.  For a fair comparison, we adopt the prompt templates described in the original CLIP~\citep{radford2021clip}, where $\dagger$ denotes results reproduced using the officially released code.}}
  \label{tab:long-tailed}
  \centering
  \fontsize{8}{9}\selectfont

{
  \setlength{\tabcolsep}{4.5pt}
  \renewcommand{\arraystretch}{0.9}
  \begin{tabular}{cl*{11}c}
    \toprule
    Scenario & Method & Flowers & DTD & Pets & Cars & UCF & Cal. & Food & SUN & Air. & Euro. & Avg. \\
    \midrule
    \multirow{4}{*}{
  \makecell[c]{%
    \textit{$\rho=0.1$}\\
    \textit{$(10:1)$}}} & CLIP$^{\dagger}$ & 70.02 & 44.31 & 86.12 & 67.15 & 69.56 & 94.07 & 84.63 & 65.30 & 25.08 & 47.06 & 65.33 \\
     & L-TTA$^{\dagger}$ & 71.54 & 44.31 & 86.88 & 68.35 & 72.74 & 94.35 & \textbf{86.01} & \textbf{67.02} & 24.77 & \textbf{56.78} & 67.27 \\

    & CLIP+HAD & 72.04 & 44.93 & 85.98 & 66.53 & 70.67 & 92.48 & 83.21 & 65.17 & \textbf{25.62} & 52.26 & 65.89 \\
    & \textbf{\method{}} & \textbf{75.13} & \textbf{45.40} & \textbf{86.95} & \textbf{68.41} & \textbf{73.21} & \textbf{94.76} & 84.58 & \textbf{67.02} & 24.69 & 54.41 & \textbf{67.46} \\
    
    \midrule
    \multirow{4}{*}{
    \makecell[c]{%
    \textit{$\rho=0.2$}\\
    \textit{$(5:1)$}}} & CLIP$^{\dagger}$ & 69.10 & 43.74 & 87.21 & 66.75 & 68.17 & 94.31 & 84.76 & 65.54 & 23.42 & 47.40 & 65.04 \\

    & L-TTA$^{\dagger}$ & 71.05 & 44.35 & 88.03 & 67.99 & 71.40 & \textbf{94.39} & \textbf{86.01} & 67.18 & 25.00 & 57.96 & 67.34 \\
    & CLIP+HAD & 71.46 & 44.47 & 88.41 & 67.81 & 70.87 & 92.69 & 84.27 & 66.01 & 26.40 & 56.32 & 66.87 \\
    & \textbf{\method{}} & \textbf{74.62} & \textbf{46.42} & \textbf{89.34} & \textbf{69.65} & \textbf{73.35} & 94.11 & 85.24 & \textbf{67.80} & \textbf{26.76} & \textbf{58.94} & \textbf{68.62} \\
    \midrule
    
    \multirow{4}{*}{
    \makecell[c]{%
    \textit{$\rho=0.5$}\\
    \textit{$(2:1)$}}} & CLIP$^{\dagger}$ & 69.10 & 44.07 & 88.47 & 65.61 & 67.05 & 93.87 & 84.73 & 65.49 & 24.01 & 47.78 & 65.02 \\
    & L-TTA$^{\dagger}$ & 71.05 & 46.16 & 90.06 & 67.18 & 71.19 & \textbf{94.60} & 86.12 & 67.53 & 25.63 & 58.97 & 67.85 \\
    & CLIP+HAD & 71.46 & 44.99 & 90.73 & 67.90 & 72.33 & 92.21 & 85.79 & 67.78 & \textbf{27.05} & 59.86 & 68.01 \\
    & \textbf{\method{}} & \textbf{74.62} & \textbf{46.66} & \textbf{91.98} & \textbf{69.83} & \textbf{75.77} & 94.52 & \textbf{86.43} & \textbf{69.30} & 26.76 & \textbf{64.25} & \textbf{70.01} \\
    \bottomrule
  \end{tabular}
  }
\end{table}

\paragraph{Robust point cloud recognition.}
To examine whether our \method{} transfers beyond image recognition, we evaluate ULIP~\cite{xue2023ulip} on ModelNet-C~\cite{ren2022modelnetc}
and three ScanObjectNN-C~\cite{uy2019scanobjectnn} variants.
Following PTA~\citep{huang2026pta}, the evaluation covers
seven corruption types at severity level 2.
As shown in Table~\ref{tab:pointcloud-robustness}, our \method{} achieves
the highest average accuracy on all four benchmarks. These results demonstrate the transferability of our \method{}.

\label{app:pointcloud-robustness}

\paragraph{{Long-tailed stream generalization.}}
{Following the long-tailed test-time adaptation protocol of L-TTA~\citep{wang2026LTTA}, we construct long-tailed streams on the same ten cross-dataset benchmarks. For each dataset, we start from its official evaluation split and subsample the classes according to an exponential class-count schedule. Specifically, let $C$ denote the number of classes and let $r\in\{0,\ldots,C-1\}$ denote the class rank from head to tail. The target number of samples for class $r$ is proportional to $n_r \propto \rho^{r/(C-1)}.$ We consider $\rho\in\{0.1,0.2,0.5\}$, corresponding to head-to-tail ratios of 10:1, 5:1, and 2:1, respectively. The CLIP+HAD results show that HAD remains beneficial in such class-imbalanced long-tailed settings, indicating its robustness. Moreover, although UTA is not specifically tailored to the long-tailed TTA setting, it remains effective under long-tailed streams.}

\subsection{Model Analysis}

\begin{figure}[t]
  \centering
  \hspace{-1.2em}
  \begin{minipage}[t]{0.25\linewidth}
    \vspace{0pt}
    \centering
    \includegraphics[width=\linewidth]{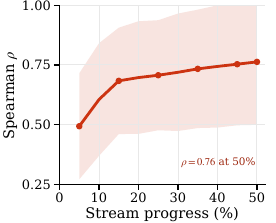}

    \hspace{0.5em}{\small (a) History--future link}
  \end{minipage}\hspace{-0.2em}
  \begin{minipage}[t]{0.25\linewidth}
    \vspace{0pt}
    \centering
    \includegraphics[width=\linewidth]{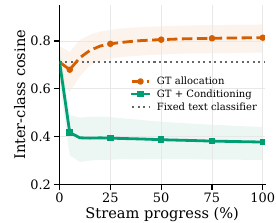}

    \hspace{0.7em}{\small (b) GT homogenization}
  \end{minipage}
  \begin{minipage}[t]{0.25\linewidth}
    \vspace{0pt}
    \centering
    \includegraphics[width=\linewidth]{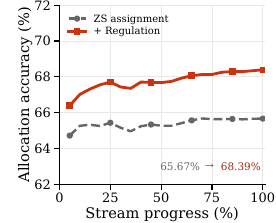}

    \hspace{1em}{\small (c) Allocation accuracy}
  \end{minipage}\hspace{0.1em}
  \begin{minipage}[t]{0.25\linewidth}
    \vspace{0pt}
    \centering
    \includegraphics[width=\linewidth]{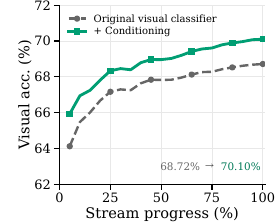}

    \hspace{1em}{\small (d) Visual classifier acc.}
  \end{minipage}
\caption{\textbf{Mechanism analysis on cross-dataset benchmarks.} (a) Class-wise Spearman correlation between historical raw zero-shot responses and subsequent prediction excess. (b) Mean inter-class cosine similarity of the original and ACC-conditioned classifier under GT allocation. (c) Cumulative allocation accuracy of zero-shot and corrected predictions. (d) Effect of ACC on cumulative visual-only accuracy. \textbf{Curves} show equally weighted averages across datasets. \textbf{Shading} indicates one standard deviation in (a) and the interquartile range in (b), both across datasets. Dataset-wise summary statistics for the mechanism diagnostics are provided in Appendix~\ref{app:mechanism-diagnostics}.}
\label{fig:mechanism-stream}
\end{figure}

\paragraph{Historical-response analysis.} To assess whether raw zero-shot responses provide a useful signal for class allocation, we examine their association with subsequent prediction bias. For each dataset, we compute each class's mean zero-shot probability over a growing prefix of the first half and its prediction excess in the fixed second half, defined as the mean probability minus the ground-truth class frequency in that half. We calculate Spearman's $\rho$ between the rankings of these two quantities across classes, then average the correlations over ten datasets. The average reaches $\rho=0.76$ at the stream midpoint (Fig.~\ref{fig:mechanism-stream}(a)), suggesting that classes with stronger historical responses tend to receive greater excess probability later. To isolate HAD from the visual classifier, we additionally evaluate a zero-shot-only variant using the same corrected-history update as the full method. This improves average allocation accuracy from 65.67\% to 68.39\% (Fig.~\ref{fig:mechanism-stream}(c)), supporting the use of corrected historical responses for subsequent allocation regulation.



\paragraph{Classifier-construction analysis.} To examine the need for classifier regulation beyond allocation correction, we construct visual classifier with and without ACC from the same class states accumulated under ground-truth allocation. The mean inter-class cosine similarity reaches 0.81 without ACC, compared with 0.38 with ACC (Fig.~\ref{fig:mechanism-stream}(b)). This supports our analysis that correct allocation alone does not ensure well-separated classifier directions. Under identical predicted assignments, ACC also improves average visual-only accuracy from 68.72\% to 70.10\% (Fig.~\ref{fig:mechanism-stream}(d)). These results support ACC's use of stream-wide coordinate activity to rescale accumulated class states. 

\paragraph{Plug-in effectiveness.}
\begin{wraptable}{r}{0.45\textwidth}    
\setlength{\belowcaptionskip}{1pt}
\vspace{-1.3em}
\caption{Effectiveness of our \method{} components as plug-ins for existing methods (\%).}
\vspace{-0.7em}
  \label{tab:uta-transfer-summary}
  \centering
  \fontsize{8}{8}\selectfont
  \setlength{\tabcolsep}{8pt}
  \begin{tabular}{lc|lc}
    \toprule
    Method & Accuracy  & Method & Accuracy  \\
    \midrule
    BCA & 65.89 & TCA & 67.77 \\
    \quad +\textbf{UTA} & \textbf{68.26} & \quad +\textbf{UTA} & \textbf{69.55} \\
    \midrule
    SCA & 67.51 & DPE & 68.28 \\
    \quad +\textbf{UTA} & \textbf{69.88} & \quad +\textbf{UTA} & \textbf{69.41} \\
    \midrule
    PTA & 69.26 & TDA & 67.89 \\
    \quad +\textbf{UTA} & \textbf{70.40} & \quad +\textbf{UTA} & \textbf{68.74} \\
    \bottomrule
  \end{tabular}
\label{tab:transfer}
\vspace{-1.3em}
\end{wraptable}
We further evaluate the proposed UTA
as plug-ins for six existing TTA methods on cross-dataset generalization benchmarks. In Table~\ref{tab:transfer}, both HAD and ACC are incorporated into the statistics-based methods (left), whereas HAD is applied to the remaining methods (right). All six baselines benefit from these additions, with an average accuracy gain of \textbf{1.61}\%. These results indicate that UTA complements different adaptation strategies. The per-dataset results are provided in Appendix~\ref{app:component-transfer}.
\paragraph{{ACC Calibration Ablation.}}
{To isolate classifier construction from allocation errors, we compare ACC with standard row normalization, coordinate-wise RMS normalization, mean-centering, and variance normalization under matched oracle allocation, as reported in Table~\ref{tab:acc-alternative-oracle}. All methods use the same streams, preceding ground-truth assignments, and accumulated class states; the current label is never used before prediction. \textbf{Notably}, Coordinate RMS substantially improves over standard row normalization, which is consistent with the shared-component decomposition in Eq.~\ref{eq:correct-write-decomposition} and the classifier homogenization observed in Figure~\ref{fig:mechanism-stream}(b). Our ACC further improves upon this baseline.}

\begin{table}[t]
  \centering

  {
  \fontsize{8}{9}\selectfont
  \setlength{\tabcolsep}{10pt}
  \caption{{Results on ACC calibration ablation. The per-dataset results are provided in Appendix~\ref{app:acc_alter}.}}
  \label{tab:acc-alternative-oracle}
  \begin{tabular}{lccccc}
    \toprule
    Metric / Method & Standard & Coordinate RMS & Mean-center & Variance norm. & \textbf{ACC (ours)} \\
    \midrule
    Visual-only & 72.89 & 74.15 & 28.35 & 45.79 & \textbf{75.84} \\
    Final prediction & 75.11 & 76.22 & 34.68 & 52.54 & \textbf{77.60} \\
    \bottomrule
  \end{tabular}
  }
\end{table}

\label{sec:component-analysis}
\paragraph{Component ablation.}
\begin{wraptable}{r}{0.4\textwidth}\centering
\fontsize{8}{8}\selectfont
\caption{Component ablations (\%).}
\vspace{-0.5em}
\label{tab:component_ablation}
\begin{tabular}{cccc}
\toprule
Visual classifier & HAD & ACC & Acc.  \\
\midrule
                  &     &     & 65.67 \\
\checkmark        &     &     & 67.11 \\
\checkmark        & \checkmark &     & 69.96 \\
\checkmark        &     & \checkmark & 67.49 \\
\checkmark        & \checkmark & \checkmark & \textbf{70.66} \\
\bottomrule
\end{tabular}
\vspace{-1.4em}

\end{wraptable}
We disentangle the contributions of HAD and ACC on the ten cross-dataset benchmarks.
The common baseline combines the zero-shot branch with a $\boldsymbol P_t$-based visual classifier using standard row normalization.
HAD and ACC provide complementary improvements on class allocation and classifier construction, with their combination achieving the best performance. The per-dataset results are provided in Appendix~\ref{app:component-ablation}.

\paragraph{Efficiency analysis.}
\begin{wraptable}{r}{0.53\textwidth}
\vspace{-1.5em}
  \caption{Efficiency analysis on ImageNet-1K.}
  \label{tab:efficiency}
  \centering
  \fontsize{8}{8}\selectfont
  \setlength{\tabcolsep}{0.8pt}
  \begin{tabular}{@{}lccc@{}}
    \toprule
    Method & Acc. (\%) $\uparrow$ & FPS (Image/Second) $\uparrow$ & Memory $\downarrow$ \\
    \midrule
    CLIP
      & 66.73 & 190.6 ($100\%$) & 356.4 MiB \\
    \midrule
    \noalign{\vskip -1.5pt}
    \multicolumn{4}{c}{\textit{Backpropagation-Based Test-Time Adaptation}} \\[-1.5pt]
    \midrule
    TPT
      & 68.98 & 2.9 ($2\%$) & 16339.0 MiB \\
    DPE
      & 71.91 & 6.6 ($3\%$) & 5700.4 MiB \\
    GS-Bias
      & 70.57 & 14.6 ($8\%$) & 702.2 MiB \\
    DLAE
      & 71.34 & 10.7 ($6\%$) & 4208.0 MiB \\
    \midrule
    \noalign{\vskip -1.5pt}
    \multicolumn{4}{c}{\textit{Backpropagation-Free Test-Time Adaptation}} \\[-1.5pt]
    \midrule
    MTA
      & 70.08 & 16.1 ($8\%$) & 1008.3 MiB \\
    BoostAdapter
      & 71.08 & 3.2 ($2\%$) & 707.6 MiB \\
    ADAPT
      & 70.55 & 4.2 ($2\%$) & 569.4 MiB \\
    \midrule
    BCA
      & 68.87 & 170.8 ($90\%$) & 359.7 MiB \\
    SCA
      & 70.20 & 108.7 ($57\%$) & 363.0 MiB \\
    PTA
      & 70.20 & 164.8 ($86\%$) & \textbf{358.4 MiB} \\
    \textbf{\method{}}
      & \textbf{71.39} & \textbf{181.1} ($95\%$) & \textbf{358.4 MiB} \\
    \bottomrule
    
  \end{tabular}

\end{wraptable}
We compare inference throughput and GPU memory usage
on ImageNet-1K in Table~\ref{tab:efficiency}.
\method{} processes \textbf{181.1} FPS,
retaining approximately \textbf{95}\% of zero-shot CLIP's
throughput. Its memory usage is \textbf{358.4} MiB, only \textbf{2.0} MiB higher than that of CLIP.
Compared with PTA, \method{} improves accuracy from
70.20\% to 71.39\% and increases throughput from
164.8 to 181.1 images per second, with the same reported
memory usage.
It also achieves approximately $\textbf{17}\times$ the throughput
of DLAE while obtaining slightly higher ImageNet accuracy.
These results demonstrate that \method{} improves
adaptation performance while maintaining near-zero-shot efficiency. {Appendix~\ref{app:flops} reports the FLOPs details of HAD and ACC.}


{\section{Discussion and Conclusion}}

\paragraph{Conclusion.}
In this paper, we proposed \textbf{UTA}, a lightweight statistics-based test-time adaptation method for vision–language models. Specifically, History-Guided Allocation Debiasing (HAD) is introduced to mitigate prediction-biased accumulation by maintaining an adaptive history of corrected class responses and regulating subsequent class allocation. To alleviate classifier homogenization, Activity-Conditioned Classifier Construction (ACC) is further designed to reweight accumulated class states according to stream-wide coordinate activity before classifier construction. By combining these two components, a more discriminative visual classifier is constructed from the test stream, complementing the fixed text classifier with target-specific visual information.  Extensive experiments across diverse benchmarks validate the effectiveness and efficiency of our method, while further demonstrating the transferability of the proposed components to existing TTA methods.



\bibliography{iclr2027_conference}

@inproceedings{radford2021clip,
  title     = {Learning Transferable Visual Models From Natural Language Supervision},
  author    = {Radford, Alec and Kim, Jong Wook and Hallacy, Chris and Ramesh, Aditya and Goh, Gabriel and Agarwal, Sandhini and Sastry, Girish and Askell, Amanda and Mishkin, Pamela and Clark, Jack and Krueger, Gretchen and Sutskever, Ilya},
  booktitle = {Proceedings of the 38th International Conference on Machine Learning},
  pages     = {8748--8763},
  year      = {2021}
}

@inproceedings{jia2021align,
  title     = {Scaling Up Visual and Vision-Language Representation Learning with Noisy Text Supervision},
  author    = {Jia, Chao and Yang, Yinfei and Xia, Ye and Chen, Yi-Ting and Parekh, Zarana and Pham, Hieu and Le, Quoc V. and Sung, Yun-Hsuan and Li, Zhen and Duerig, Tom},
  booktitle = {Proceedings of the 38th International Conference on Machine Learning},
  pages     = {4904--4916},
  year      = {2021}
}

@article{zhou2022coop,
  title   = {Learning to Prompt for Vision-Language Models},
  author  = {Zhou, Kaiyang and Yang, Jingkang and Loy, Chen Change and Liu, Ziwei},
  journal = {International Journal of Computer Vision},
  volume  = {130},
  pages   = {233--250},
  year    = {2022}
}

@inproceedings{zhou2022cocoop,
  title     = {Conditional Prompt Learning for Vision-Language Models},
  author    = {Zhou, Kaiyang and Yang, Jingkang and Loy, Chen Change and Liu, Ziwei},
  booktitle = {Proceedings of the IEEE/CVF Conference on Computer Vision and Pattern Recognition},
  pages     = {16816--16825},
  year      = {2022}
}

@inproceedings{khattak2023maple,
  title     = {{MaPLe}: Multi-modal Prompt Learning},
  author    = {Khattak, Muhammad Uzair and Rasheed, Hanoona and Maaz, Muhammad and Khan, Salman and Khan, Fahad Shahbaz},
  booktitle = {Proceedings of the IEEE/CVF Conference on Computer Vision and Pattern Recognition},
  pages     = {19113--19122},
  year      = {2023}
}

@inproceedings{chen2023plot,
  title     = {{PLOT}: Prompt Learning with Optimal Transport for Vision-Language Models},
  author    = {Chen, Guangyi and Yao, Weiran and Song, Xiangchen and Li, Xinyue and Rao, Yongming and Zhang, Kun},
  booktitle = {International Conference on Learning Representations},
  year      = {2023}
}

@article{gao2024clipadapter,
  title   = {{CLIP}-Adapter: Better Vision-Language Models with Feature Adapters},
  author  = {Gao, Peng and Geng, Shijie and Zhang, Renrui and Ma, Teli and Fang, Rongyao and Zhang, Yongfeng and Li, Hongsheng and Qiao, Yu},
  journal = {International Journal of Computer Vision},
  volume  = {132},
  pages   = {5813--5831},
  year    = {2024}
}

@inproceedings{zhang2022tipadapter,
  title     = {Tip-Adapter: Training-Free Adaption of {CLIP} for Few-Shot Classification},
  author    = {Zhang, Renrui and Zhang, Wei and Fang, Rongyao and Gao, Peng and Li, Kunchang and Dai, Jifeng and Qiao, Yu and Li, Hongsheng},
  booktitle = {Computer Vision--ECCV 2022},
  pages     = {493--510},
  year      = {2022}
}

@inproceedings{xie2025textrefiner,
  title     = {TextRefiner: Internal Visual Feature as Efficient Refiner for Vision-Language Models Prompt Tuning},
  author    = {Xie, Jingjing and Zhang, Yuxin and Peng, Jun and Huang, Zhaohong and Cao, Liujuan},
  booktitle = {Proceedings of the AAAI Conference on Artificial Intelligence},
  year      = {2025}
}

@inproceedings{shu2022tpt,
  title     = {Test-Time Prompt Tuning for Zero-Shot Generalization in Vision-Language Models},
  author    = {Shu, Manli and Nie, Weili and Huang, De-An and Yu, Zhiding and Goldstein, Tom and Anandkumar, Anima and Xiao, Chaowei},
  booktitle = {Advances in Neural Information Processing Systems},
  volume    = {35},
  pages     = {14274--14289},
  year      = {2022}
}

@inproceedings{guan2025sca,
  title     = {Statistics Caching Test-Time Adaptation for Vision-Language Models},
  author    = {Guan, Zenghao and Zhou, Yucan and Liu, Wu and Gu, Xiaoyan},
  booktitle = {Advances in Neural Information Processing Systems},
  year      = {2025}
}

@inproceedings{zhou2025bca,
  title     = {Bayesian Test-Time Adaptation for Vision-Language Models},
  author    = {Zhou, Lihua and Ye, Mao and Li, Shuaifeng and Li, Nianxin and Zhu, Xiatian and Deng, Lei and Liu, Hongbin and Lei, Zhen},
  booktitle = {Proceedings of the Computer Vision and Pattern Recognition Conference},
  pages     = {29999--30009},
  year      = {2025}
}

@inproceedings{feng2023difftpt,
  title     = {Diverse Data Augmentation with Diffusions for Effective Test-time Prompt Tuning},
  author    = {Feng, Chun-Mei and Yu, Kai and Liu, Yong and Khan, Salman and Zuo, Wangmeng},
  booktitle = {Proceedings of the IEEE/CVF International Conference on Computer Vision},
  pages     = {2704--2714},
  year      = {2023}
}

@inproceedings{zhang2024boostadapter,
  title     = {BoostAdapter: Improving Vision-Language Test-Time Adaptation via Regional Bootstrapping},
  author    = {Zhang, Taolin and Wang, Jinpeng and Guo, Hang and Dai, Tao and Chen, Bin and Xia, Shu-Tao},
  booktitle = {Advances in Neural Information Processing Systems},
  volume    = {37},
  year      = {2024}
}

@inproceedings{zanella2024mta,
  title     = {On the Test-Time Zero-Shot Generalization of Vision-Language Models: Do We Really Need Prompt Learning?},
  author    = {Zanella, Maxime and Ben Ayed, Ismail},
  booktitle = {Proceedings of the IEEE/CVF Conference on Computer Vision and Pattern Recognition},
  pages     = {23783--23793},
  year      = {2024}
}

@inproceedings{karmanov2024tda,
  title     = {Efficient Test-Time Adaptation of Vision-Language Models},
  author    = {Karmanov, Adilbek and Guan, Dayan and Lu, Shijian and El Saddik, Abdulmotaleb and Xing, Eric},
  booktitle = {Proceedings of the IEEE/CVF Conference on Computer Vision and Pattern Recognition},
  pages     = {14162--14171},
  year      = {2024}
}

@inproceedings{zhang2024dpe,
  title     = {Dual Prototype Evolving for Test-Time Generalization of Vision-Language Models},
  author    = {Zhang, Ce and Stepputtis, Simon and Sycara, Katia and Xie, Yaqi},
  booktitle = {Advances in Neural Information Processing Systems},
  volume    = {37},
  pages     = {32111--32136},
  year      = {2024}
}

@inproceedings{zhang2024histpt,
  title     = {Historical Test-time Prompt Tuning for Vision Foundation Models},
  author    = {Zhang, Jingyi and Huang, Jiaxing and Zhang, Xiaoqin and Shao, Ling and Lu, Shijian},
  booktitle = {Advances in Neural Information Processing Systems},
  volume    = {37},
  pages     = {12872--12896},
  year      = {2024}
}

@inproceedings{huang2025gsbias,
  title     = {{GS}-Bias: Global-Spatial Bias Learner for Single-Image Test-Time Adaptation of Vision-Language Models},
  author    = {Huang, Zhaohong and Zhang, Yuxin and Xie, Jingjing and Chao, Fei and Ji, Rongrong},
  booktitle = {Proceedings of the 42nd International Conference on Machine Learning},
  series    = {Proceedings of Machine Learning Research},
  volume    = {267},
  pages     = {26162--26174},
  year      = {2025}
}

@inproceedings{wu2026dlae,
  title     = {Dynamic Logits Adjustment and Exploration for Test-Time Adaptation in Vision Language Models},
  author    = {Wu, Haoyan and Liu, Yahao and Lei, Yinjie and Duan, Lixin and Li, Wen},
  booktitle = {Proceedings of the IEEE/CVF Conference on Computer Vision and Pattern Recognition},
  pages     = {3143--3153},
  year      = {2026}
}

@inproceedings{zhang2026a2memory,
  title     = {Learning to Memorize with Attributive and Associative Memory for Online Test-Time Adaptation of Vision-Language Models},
  author    = {Zhang, Yuchao and Wang, Hao and Zhang, Fan and Mi, Qirui and Yang, Mengyue and Wang, Yisen and Wang, Jun and Li, Haoxuan and Lin, Zhouchen},
  booktitle = {Proceedings of the 43rd International Conference on Machine Learning},
  year      = {2026}
}

@inproceedings{luo2026d2o,
  title     = {{$D^2$O}: A Dual Debiasing Operator for Training-Free Test-Time Adaptation of Vision--Language Models},
  author    = {Luo, Yihong and He, Wenwu and Liang, Dong and Zhou, Yihang and Cui, Zhuo-Xu},
  booktitle = {Proceedings of the 43rd International Conference on Machine Learning},
  year      = {2026}
}

@inproceedings{wu2026adte,
  title     = {Adaptive Debiasing Tsallis Entropy for Test-Time Adaptation},
  author    = {Wu, Xiangyu and Jiang, Dongming and Yu, Feng and Tian, Yueying and Tang, Jiaqi and Chen, Qing-Guo and Yang, Yang and Lu, Jianfeng},
  booktitle = {International Conference on Learning Representations},
  year      = {2026}
}

@inproceedings{wang2026ltta,
  title     = {Long-Tailed Test-Time Adaptation for Vision-Language Models},
  author    = {Wang, Xucong and Zhao, Zhe and Wang, Zekun and Cao, Xiaofeng and Wang, Xu and Wu, Di and Wang, Pengkun and Wang, Yang},
  booktitle = {International Conference on Learning Representations},
  year      = {2026}
}

@inproceedings{deng2026panda,
  title     = {Panda: Test-Time Adaptation with Negative Data Augmentation},
  author    = {Deng, Ruxi and Bao, Wenxuan and Wei, Tianxin and He, Jingrui},
  booktitle = {Proceedings of the AAAI Conference on Artificial Intelligence},
  volume    = {40},
  pages     = {3551--3559},
  year      = {2026},
  doi       = {10.1609/aaai.v40i5.37353}
}

@inproceedings{song2026d2tpt,
  title     = {Doubly Debiased Test-Time Prompt Tuning for Vision-Language Models},
  author    = {Song, Fei and Li, Yi and Wang, Rui and Zhou, Jiahuan and Zheng, Changwen and Li, Jiangmeng},
  booktitle = {Proceedings of the AAAI Conference on Artificial Intelligence},
  volume    = {40},
  pages     = {9069--9078},
  year      = {2026},
  doi       = {10.1609/aaai.v40i11.37863}
}

@inproceedings{wang2025tca,
  title     = {Is Less More? Exploring Token Condensation as Training-free Test-time Adaptation},
  author    = {Wang, Zixin and Gong, Dong and Wang, Sen and Huang, Zi and Luo, Yadan},
  booktitle = {Proceedings of the IEEE/CVF International Conference on Computer Vision},
  pages     = {144--154},
  year      = {2025}
}

@inproceedings{zhang2025adapt,
  title     = {Backpropagation-Free Test-Time Adaptation via Probabilistic Gaussian Alignment},
  author    = {Zhang, Youjia and Kim, Youngeun and Choi, Young-Geun and Kim, Hongyeob and Liu, Huiling and Hong, Sungeun},
  booktitle = {Advances in Neural Information Processing Systems},
  volume    = {38},
  pages     = {76280--76310},
  year      = {2025}
}

@inproceedings{nilsback2008flowers,
  title     = {Automated Flower Classification over a Large Number of Classes},
  author    = {Nilsback, Maria-Elena and Zisserman, Andrew},
  booktitle = {Indian Conference on Computer Vision, Graphics and Image Processing},
  year      = {2008},
  url       = {https://www.robots.ox.ac.uk/~vgg/publications/2008/Nilsback08/}
}

@inproceedings{cimpoi2014dtd,
  title     = {Describing Textures in the Wild},
  author    = {Cimpoi, Mircea and Maji, Subhransu and Kokkinos, Iasonas and Mohamed, Sammy and Vedaldi, Andrea},
  booktitle = {Proceedings of the IEEE Conference on Computer Vision and Pattern Recognition},
  year      = {2014},
  url       = {https://www.robots.ox.ac.uk/~vgg/publications/2014/Cimpoi14/}
}

@inproceedings{parkhi2012pets,
  title     = {Cats and Dogs},
  author    = {Parkhi, Omkar M. and Vedaldi, Andrea and Zisserman, Andrew and Jawahar, C. V.},
  booktitle = {Proceedings of the IEEE Conference on Computer Vision and Pattern Recognition},
  year      = {2012},
  url       = {https://www.robots.ox.ac.uk/~vgg/publications/2012/parkhi12a/}
}

@inproceedings{krause2013cars,
  title     = {{3D} Object Representations for Fine-Grained Categorization},
  author    = {Krause, Jonathan and Stark, Michael and Deng, Jia and Fei-Fei, Li},
  booktitle = {Proceedings of the IEEE International Conference on Computer Vision Workshops},
  pages     = {554--561},
  year      = {2013},
  url       = {https://openaccess.thecvf.com/content_iccv_workshops_2013/W19/html/Krause_3D_Object_Representations_2013_ICCV_paper.html}
}

@techreport{soomro2012ucf101,
  title       = {{UCF101}: A Dataset of 101 Human Actions Classes From Videos in The Wild},
  author      = {Soomro, Khurram and Zamir, Amir Roshan and Shah, Mubarak},
  institution = {Center for Research in Computer Vision, University of Central Florida},
  number      = {CRCV-TR-12-01},
  year        = {2012},
  url         = {https://www.crcv.ucf.edu/papers/UCF101_CRCV-TR-12-01.pdf}
}

@inproceedings{feifei2004caltech101,
  title     = {Learning Generative Visual Models from Few Training Examples: An Incremental Bayesian Approach Tested on 101 Object Categories},
  author    = {Fei-Fei, Li and Fergus, Rob and Perona, Pietro},
  booktitle = {IEEE Conference on Computer Vision and Pattern Recognition Workshop},
  year      = {2004},
  url       = {https://cs.stanford.edu/groups/vision/documents/Fei-FeiFergusPerona_GMBV04.pdf}
}

@inproceedings{bossard2014food101,
  title     = {{Food-101} -- Mining Discriminative Components with Random Forests},
  author    = {Bossard, Lukas and Guillaumin, Matthieu and Van Gool, Luc},
  booktitle = {Computer Vision--ECCV 2014},
  year      = {2014},
  url       = {https://data.vision.ee.ethz.ch/cvl/datasets_extra/food-101/}
}

@inproceedings{xiao2010sun397,
  title     = {{SUN} Database: Large-Scale Scene Recognition from Abbey to Zoo},
  author    = {Xiao, Jianxiong and Hays, James and Ehinger, Krista A. and Oliva, Aude and Torralba, Antonio},
  booktitle = {Proceedings of the IEEE Conference on Computer Vision and Pattern Recognition},
  year      = {2010},
  url       = {https://faculty.cc.gatech.edu/~hays/papers/sun.pdf}
}

@article{maji2013aircraft,
  title   = {Fine-Grained Visual Classification of Aircraft},
  author  = {Maji, Subhransu and Rahtu, Esa and Kannala, Juho and Blaschko, Matthew and Vedaldi, Andrea},
  journal = {arXiv preprint arXiv:1306.5151},
  year    = {2013},
  url     = {https://arxiv.org/abs/1306.5151}
}

@article{helber2019eurosat,
  title   = {{EuroSAT}: A Novel Dataset and Deep Learning Benchmark for Land Use and Land Cover Classification},
  author  = {Helber, Patrick and Bischke, Benjamin and Dengel, Andreas and Borth, Damian},
  journal = {IEEE Journal of Selected Topics in Applied Earth Observations and Remote Sensing},
  year    = {2019},
  url     = {https://github.com/phelber/EuroSAT}
}

@inproceedings{hendrycks2021imageneta,
  title     = {Natural Adversarial Examples},
  author    = {Hendrycks, Dan and Zhao, Kevin and Basart, Steven and Steinhardt, Jacob and Song, Dawn},
  booktitle = {Proceedings of the IEEE/CVF Conference on Computer Vision and Pattern Recognition},
  pages     = {15262--15271},
  year      = {2021},
  url       = {https://openaccess.thecvf.com/content/CVPR2021/html/Hendrycks_Natural_Adversarial_Examples_CVPR_2021_paper.html}
}

@inproceedings{recht2019imagenetv2,
  title     = {Do {ImageNet} Classifiers Generalize to {ImageNet}?},
  author    = {Recht, Benjamin and Roelofs, Rebecca and Schmidt, Ludwig and Shankar, Vaishaal},
  booktitle = {Proceedings of the 36th International Conference on Machine Learning},
  volume    = {97},
  pages     = {5389--5400},
  year      = {2019},
  url       = {https://proceedings.mlr.press/v97/recht19a.html}
}

@inproceedings{hendrycks2021imagenetr,
  title     = {The Many Faces of Robustness: A Critical Analysis of Out-of-Distribution Generalization},
  author    = {Hendrycks, Dan and Basart, Steven and Mu, Norman and Kadavath, Saurav and Wang, Frank and Dorundo, Evan and Desai, Rahul and Zhu, Tyler and Parajuli, Samyak and Guo, Mike and Song, Dawn and Steinhardt, Jacob and Gilmer, Justin},
  booktitle = {Proceedings of the IEEE/CVF International Conference on Computer Vision},
  pages     = {8340--8349},
  year      = {2021},
  url       = {https://openaccess.thecvf.com/content/ICCV2021/html/Hendrycks_The_Many_Faces_of_Robustness_A_Critical_Analysis_of_Out-of-Distribution_ICCV_2021_paper.html}
}

@inproceedings{wang2019sketch,
  title     = {Learning Robust Global Representations by Penalizing Local Predictive Power},
  author    = {Wang, Haohan and Ge, Songwei and Xing, Eric P. and Lipton, Zachary C.},
  booktitle = {Advances in Neural Information Processing Systems},
  volume    = {32},
  year      = {2019},
  url       = {https://papers.nips.cc/paper/2019/hash/3eefceb8087e964f89c2d59e8a249915-Abstract.html}
}

@inproceedings{zanella2025stata,
  title     = {Realistic Test-Time Adaptation of Vision-Language Models},
  author    = {Zanella, Maxime and Fuchs, Cl{\'e}ment and De Vleeschouwer, Christophe and Ben Ayed, Ismail},
  booktitle = {Proceedings of the IEEE/CVF Conference on Computer Vision and Pattern Recognition},
  pages     = {25103--25112},
  year      = {2025}
}

@inproceedings{dai2025freetta,
  title     = {Free on the Fly: Enhancing Flexibility in Test-Time Adaptation with Online {EM}},
  author    = {Dai, Qiyuan and Yang, Sibei},
  booktitle = {Proceedings of the IEEE/CVF Conference on Computer Vision and Pattern Recognition},
  pages     = {9538--9548},
  year      = {2025}
}

@inproceedings{han2025dota,
  title     = {{DOTA}: Distributional Test-time Adaptation of Vision-Language Models},
  author    = {Han, Zongbo and Yang, Jialong and Wang, Guangyu and Li, Junfan and Xu, Qianli and Shou, Mike Zheng and Zhang, Changqing},
  booktitle = {Advances in Neural Information Processing Systems},
  volume    = {38},
  year      = {2025},
  url       = {https://proceedings.nips.cc/paper_files/paper/2025/hash/d24189d251aa453b6d2eb3421ec48bcc-Abstract-Conference.html}
}

@inproceedings{zhai2022lit,
  title     = {{LiT}: Zero-Shot Transfer With Locked-Image Text Tuning},
  author    = {Zhai, Xiaohua and Wang, Xiao and Mustafa, Basil and Steiner, Andreas and Keysers, Daniel and Kolesnikov, Alexander and Beyer, Lucas},
  booktitle = {Proceedings of the IEEE/CVF Conference on Computer Vision and Pattern Recognition},
  pages     = {18123--18133},
  year      = {2022}
}

@inproceedings{zhai2023siglip,
  title     = {Sigmoid Loss for Language Image Pre-Training},
  author    = {Zhai, Xiaohua and Mustafa, Basil and Kolesnikov, Alexander and Beyer, Lucas},
  booktitle = {Proceedings of the IEEE/CVF International Conference on Computer Vision},
  pages     = {11975--11986},
  year      = {2023}
}

@inproceedings{ren2022modelnetc,
  title     = {Benchmarking and Analyzing Point Cloud Classification under Corruptions},
  author    = {Ren, Jiawei and Pan, Liang and Liu, Ziwei},
  booktitle = {Proceedings of the 39th International Conference on Machine Learning},
  year      = {2022}
}

@inproceedings{uy2019scanobjectnn,
  title     = {Revisiting Point Cloud Classification: A New Benchmark Dataset and Classification Model on Real-World Data},
  author    = {Uy, Mikaela Angelina and Pham, Quang-Hieu and Hua, Binh-Son and Nguyen, Duc Thanh and Yeung, Sai-Kit},
  booktitle = {Proceedings of the IEEE/CVF International Conference on Computer Vision},
  year      = {2019}
}

@inproceedings{xue2023ulip,
  title     = {{ULIP}: Learning a Unified Representation of Language, Images, and Point Clouds for {3D} Understanding},
  author    = {Xue, Le and Gao, Mingfei and Xing, Chen and Mart{\'\i}n-Mart{\'\i}n, Roberto and Wu, Jiajun and Xiong, Caiming and Xu, Ran and Niebles, Juan Carlos and Savarese, Silvio},
  booktitle = {Proceedings of the IEEE/CVF Conference on Computer Vision and Pattern Recognition},
  year      = {2023}
}

@inproceedings{sun2025pointcache,
  title     = {Point-Cache: Test-Time Dynamic and Hierarchical Cache for Robust and Generalizable Point Cloud Analysis},
  author    = {Sun, Hongyu and Ke, Qiuhong and Cheng, Ming and Wang, Yongcai and Li, Deying and Gou, Chenhui and Cai, Jianfei},
  booktitle = {Proceedings of the IEEE/CVF Conference on Computer Vision and Pattern Recognition},
  year      = {2025}
}

@inproceedings{huang2026pta,
  title     = {Prototype-Based Test-Time Adaptation of Vision-Language Models},
  author    = {Huang, Zhaohong and Zhang, Yuxin and Liu, Wenjing and Chao, Fei and Ji, Rongrong},
  booktitle = {Proceedings of the 43rd International Conference on Machine Learning},
  year      = {2026}
}

@inproceedings{yao2023kgcoop,
  title     = {Visual-Language Prompt Tuning With Knowledge-Guided Context Optimization},
  author    = {Yao, Hantao and Zhang, Rui and Xu, Changsheng},
  booktitle = {Proceedings of the IEEE/CVF Conference on Computer Vision and Pattern Recognition},
  pages     = {6757--6767},
  year      = {2023}
}

@inproceedings{khattak2023promptsrc,
  title     = {Self-regulating Prompts: Foundational Model Adaptation without Forgetting},
  author    = {Khattak, Muhammad Uzair and Wasim, Syed Talal and Naseer, Muzammal and Khan, Salman and Yang, Ming-Hsuan and Khan, Fahad Shahbaz},
  booktitle = {Proceedings of the IEEE/CVF International Conference on Computer Vision},
  pages     = {15190--15200},
  year      = {2023}
}

@inproceedings{dosovitskiy2021vit,
  title     = {An Image is Worth 16x16 Words: Transformers for Image Recognition at Scale},
  author    = {Dosovitskiy, Alexey and Beyer, Lucas and Kolesnikov, Alexander and Weissenborn, Dirk and Zhai, Xiaohua and Unterthiner, Thomas and Dehghani, Mostafa and Minderer, Matthias and Heigold, Georg and Gelly, Sylvain and Uszkoreit, Jakob and Houlsby, Neil},
  booktitle = {International Conference on Learning Representations},
  year      = {2021},
  url       = {https://openreview.net/forum?id=YicbFdNTTy}
}

@inproceedings{deng2009imagenet,
  title     = {{ImageNet}: A Large-Scale Hierarchical Image Database},
  author    = {Deng, Jia and Dong, Wei and Socher, Richard and Li, Li-Jia and Li, Kai and Fei-Fei, Li},
  booktitle = {Proceedings of the IEEE Conference on Computer Vision and Pattern Recognition},
  pages     = {248--255},
  year      = {2009}
}

@article{russakovsky2015ilsvrc,
  title   = {{ImageNet} Large Scale Visual Recognition Challenge},
  author  = {Russakovsky, Olga and Deng, Jia and Su, Hao and Krause, Jonathan and Satheesh, Sanjeev and Ma, Sean and Huang, Zhiheng and Karpathy, Andrej and Khosla, Aditya and Bernstein, Michael and Berg, Alexander C. and Fei-Fei, Li},
  journal = {International Journal of Computer Vision},
  volume  = {115},
  number  = {3},
  pages   = {211--252},
  year    = {2015}
}
\bibliographystyle{iclr2027_conference}

\clearpage
\appendix
\section{Theoretical Analysis}
\subsection{Hard-Allocation Risk under an Offset-Aligned Correction}
\label{app:theory1}
Let $(X,Y)\sim\mathcal D$, with input marginal $\mathcal D_X$.
Assume that, for $\mathcal D_X$-almost every $x$,
$p_c^\star(x)=\Pr_{\mathcal D}(Y=c\mid X=x)>0$ for every class $c$, and
\begin{equation}
    z_c(x)=\log p_c^\star(x)+\beta_c+\zeta(x),
\end{equation}
where $\beta\in\mathbb R^C$ is class-dependent and
$\zeta(x)$ is independent of the class index.
Consider a fixed correction $\gamma\in\mathbb R^C$ satisfying
\begin{equation}
    0\le\gamma_c-\gamma_j\le\beta_c-\beta_j,
    \qquad
    \text{whenever } \beta_c\ge\beta_j.
    \label{eq:appendix_offset_condition}
\end{equation}

\paragraph{Proposition 1.}
\label{proposition}
Let \(\hat y(x)=\arg\max_c z_c(x)\) and
\(\hat y_\gamma(x)=\arg\max_c [z_c(x)-\gamma_c]\), using the same fixed class ordering to break ties.
Under Eqs. (14)–(15), for \(D_X\)-almost every \(x\),
\begin{equation}
p^\star_{\hat y_\gamma(x)}(x)\ge p^\star_{\hat y(x)}(x).
\end{equation}
Consequently,
\begin{equation}
\epsilon_{\mathrm{alloc}}(\hat y_\gamma)
\le
\epsilon_{\mathrm{alloc}}(\hat y).
\end{equation}

\paragraph{Proof.}
Fix $x$ and abbreviate $a=\hat y(x)$ and $b=\hat y_\gamma(x)$.
There is nothing to prove when $a=b$. Otherwise, optimality before and
after correction gives
\begin{equation}
 0\le z_a(x)-z_b(x)\le\gamma_a-\gamma_b.
\end{equation}
If $\gamma_a=\gamma_b$, these inequalities imply $z_a=z_b$, and the
corrected scores of $a$ and $b$ are also equal. The unchanged priority
ordering would then preclude a change from $a$ to $b$.
Consequently, $\gamma_a>\gamma_b$.
If $\beta_a\le\beta_b$, applying
Eq.~\ref{eq:appendix_offset_condition} to $(b,a)$ would instead give
$\gamma_b\ge\gamma_a$, a contradiction. Thus $\beta_a>\beta_b$, and
\begin{equation}
 0\le z_a-z_b\le\gamma_a-\gamma_b\le\beta_a-\beta_b.
\end{equation}
The class-independent term $\zeta(x)$ cancels, so
\begin{equation}
 \log\frac{p_b^\star(x)}{p_a^\star(x)}
 =z_b(x)-z_a(x)+\beta_a-\beta_b\ge0.
\end{equation}
It follows that $p_b^\star(x)\ge p_a^\star(x)$. Finally,
\begin{equation}
 \epsilon_{\mathrm{alloc}}(\hat y_\gamma)
 =\mathbb E_X[1-p_{\hat y_\gamma(X)}^\star(X)]
 \le\mathbb E_X[1-p_{\hat y(X)}^\star(X)]
 =\epsilon_{\mathrm{alloc}}(\hat y).
\end{equation}
This proves Proposition~\ref{proposition} and the hard-allocation risk inequality in Eq.~\ref{eq:hp_allocation_risk}.

\paragraph{Scope.}
This proposition provides a sufficient condition for non-increasing hard-allocation risk under the idealized posterior model. The implemented history-based correction is not assumed to satisfy Eq.~\ref{eq:appendix_offset_condition} exactly; rather, the result motivates offset-aligned regulation of class allocation.

\subsection{Classifier Construction and Common-Energy Analysis}
\label{app:acc-analysis}

\paragraph{From stream statistics to class-state statistics.}
Under the additive update
$P_t=P_{t-1}+A_tf_t$ with $P_0=e$ and
$\mathbf 1^\top A_t=1$, define the mean class state
$\bar v_t=C^{-1}\sum_c P_{t,c,:}^\top$ and the mean text classifier
$\bar e=C^{-1}\sum_c e_c$.
Summing the state update across classes yields
\begin{equation}
    \bar v_t
    =
    \bar e+\frac{1}{C}\sum_{i=1}^{t}f_i
    =
    \bar e+\frac{t}{C}\mu_t.
\end{equation}
Thus, the stream-wide mean contributes a shared component to the
average accumulated class state under both oracle and predicted
simplex-valued allocations.

\paragraph{Optimal direction under the activity-weighted criterion.}
Let $G\in(0,\infty)^D$, $H=\operatorname{Diag}(G)$, and $s\neq0$.
For any nonzero $w$,
\begin{equation}
s^\top w
=
(H^{-1/2}s)^\top(H^{1/2}w)
\le
\sqrt{s^\top H^{-1}s}\sqrt{w^\top Hw}.
\end{equation}
Therefore,
\begin{equation}
\frac{s^\top w}{\sqrt{w^\top Hw}}
\le
\sqrt{s^\top H^{-1}s},
\end{equation}
with equality when $w$ is a positive multiple of $H^{-1}s$.
Imposing $\|w\|_2=1$ gives
\begin{equation}
w^\star
=
\frac{H^{-1}s}{\|H^{-1}s\|_2}
=
\frac{s\oslash G}{\|s\oslash G\|_2}.
\end{equation}
This establishes Eq.~\ref{eq:activity-relative-direction} for the proposed activity-weighted criterion.

\paragraph{Effect on the pre-normalization common-energy fraction.}
Let $V\in\mathbb R^{C\times D}$ be a nonzero class-state matrix, with rows
$v_c^\top$, and define $\bar v=C^{-1}\sum_c v_c$.
For each coordinate, let
\begin{equation}
 U_d=\bar v_d^2,\qquad
 B_d=\frac1C\sum_c(v_{c,d}-\bar v_d)^2,\qquad
 T_d=U_d+B_d=\frac1C\sum_c v_{c,d}^2.
\end{equation}
Write $\rho_{\mathrm{com}}=\sum_d U_d/\sum_d T_d$.
On coordinates with $T_d>0$, define
\begin{equation}
 \nu_d=\frac{T_d}{\sum_eT_e},\qquad
 r_d=\frac{U_d}{T_d},\qquad h_d=G_d^{-2}.
\end{equation}
Coordinates with $T_d=0$ contribute neither common nor total energy
and can be omitted. Under $V'=V\operatorname{Diag}(G)^{-1}$, the
coordinate energies become $U'_d=h_dU_d$, $B'_d=h_dB_d$, and
$T'_d=h_dT_d$. It follows that
\begin{align}
 \rho'_{\mathrm{com}}-\rho_{\mathrm{com}}
 &=\frac{\mathbb E_\nu[hr]}{\mathbb E_\nu[h]}
       -\mathbb E_\nu[r]
 =\frac{\operatorname{Cov}_\nu(h,r)}{\mathbb E_\nu[h]}.
 \label{eq:app-common-fraction}
\end{align}
Equation~\ref{eq:app-common-fraction} shows that ACC decreases the pre-normalization common-energy fraction exactly when $\operatorname{Cov}_\nu(h,r)<0$. Since \(h_d=G_d^{-2}\) decreases with coordinate activity, this condition is satisfied when highly active coordinates tend to carry above-average common-energy fractions.

\paragraph{Relationship to normalized classifier geometry.}
For unit-normalized classifier directions,
\begin{equation}
\rho_{\mathrm{com}}(W)
=
\frac{1+(C-1)\bar\kappa}{C},
\end{equation}
where \(\bar\kappa\) is the mean pairwise cosine similarity. Thus, after normalization, common energy and mean pairwise cosine describe the same geometry. Because ACC acts before row normalization, this covariance analysis characterizes its pre-normalization effect, while the resulting angular separation is evaluated empirically in Fig.~\ref{fig:mechanism-stream}(b) and Appendix~\ref{app:mechanism-diagnostics}.

\section{Online inference procedure}
\label{app:pseudocode}
\begin{algorithm}[H]
  \caption{Online inference of \method{}}
  \label{alg:uta-online}
  \small
  \noindent\textbf{Input:} visual encoder $\Phi_v$, text classifier $\boldsymbol e$, test stream $\{x_t\}$, allocation size $k$.\par
  \vspace{2pt}
  \renewcommand{\arraystretch}{1.08}
  \begin{tabular*}{\linewidth}{@{}r@{\hspace{0.8em}}p{0.70\linewidth}@{\extracolsep{\fill}}r@{}}
  1: & \textbf{Initialize}: historical response state $\boldsymbol M_0=\boldsymbol0$,
       accumulated class states $\boldsymbol P_0=\boldsymbol e$, and coordinate-activity vector $\boldsymbol G_0=\boldsymbol1$. & \\
  2: & \textbf{for} each test sample $\boldsymbol x_t$ \textbf{do} & \\
  
  3: & Obtain \(\boldsymbol f_t\), zero-shot textual logits \(\boldsymbol z_t^{\mathrm{text}}\) and probabilities \(\boldsymbol p_t\) by $\Phi_v$ and $\boldsymbol e$.        & $\triangleright$ Eq.~(\ref{eq:zero-shot-posterior}) \\

  4: & Compute $\boldsymbol\delta_t$ from $\boldsymbol M_{t-1}$ and
       obtain $\boldsymbol q_t$.
       & $\triangleright$ Eq.~(\ref{eq:exposure-statistics})$\sim$(\ref{eq:routing-control}) \\
  5: & Set $\boldsymbol A_t=\mathcal S_k(\boldsymbol q_t)$, and update $\boldsymbol P_t$ and $\boldsymbol G_t$.
       & $\triangleright$ Eq.~(\ref{eq:pg-statistics}) \\
  6: & Construct $\boldsymbol W_t$, compute \(\boldsymbol z_t^{\mathrm{UTA}}\) and output \(\hat y_t\).
       & $\triangleright$ Eq.~(\ref{eq:row-normalized-readout})$\sim$(\ref{eq:final-logits}) \\
  7: & Update $\boldsymbol M_t = \boldsymbol M_{t-1} + \boldsymbol q_t$.&\\
  8: & \textbf{end for} &
  \end{tabular*}
\end{algorithm}

\section{Supplementary Experiments}
\label{app:additional-results}

\subsection{Class-wise response mismatch.}
\label{app:mismatch} 
\begin{figure}[H]
  \centering
  \includegraphics[width=\linewidth]{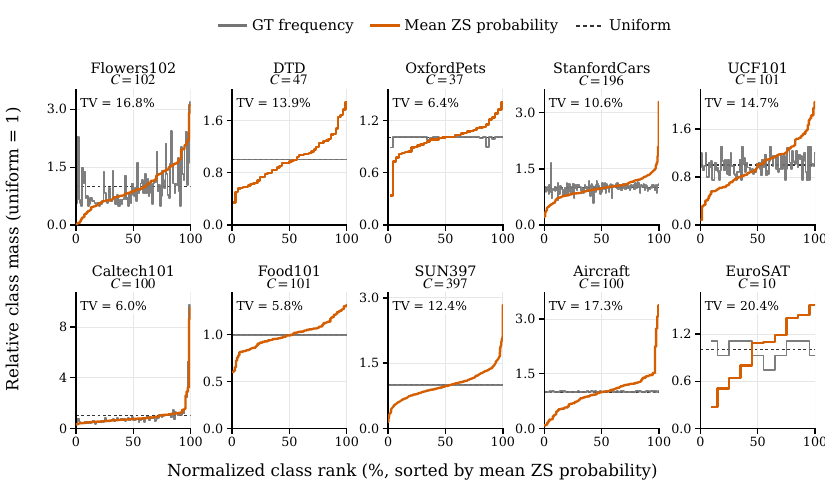}
\caption{
Class-wise mismatch between zero-shot responses and empirical label
frequencies on the ten cross-dataset benchmarks.
Within each dataset, classes are sorted by their mean raw zero-shot
probability, and the ground-truth frequencies are reordered using
the same class indices.
Both curves are normalized by the uniform class mass $1/C$, so the
dotted horizontal line corresponds to a uniform distribution.
The reported TV value measures the total-variation distance between
the mean zero-shot response and the empirical label distribution.
}
  \label{fig:distribution-profiles-all10}
\end{figure}

Figure~\ref{fig:distribution-profiles-all10} extends the DTD example in Figure~\ref{fig:1}(a) to all ten cross-dataset benchmarks. Across datasets, the mean zero-shot response is generally not aligned with the empirical label frequency, indicating persistent class-wise response preferences rather than a dataset-specific phenomenon. Notably, this mismatch remains visible even on datasets with nearly uniform empirical class frequencies, such as DTD, Food101, and SUN397, suggesting that it cannot be attributed solely to class imbalance. The corresponding TV distances range from 5.8\% to 20.4\%, further illustrating that the magnitude of the mismatch varies across datasets.

\begin{table}[t]
  \centering
\caption{
Dataset-wise mechanism diagnostics on the ten cross-dataset benchmarks.
TV denotes total-variation distance.
History--future correlation is the class-wise Spearman correlation
between first-half mean zero-shot responses and second-half prediction excess.
Allocation accuracy is measured in a zero-shot-only, past-only HAD diagnostic.
Classifier-construction comparisons use matched assignments, and visual
accuracy excludes final text-logit fusion.}
  \label{tab:mechanism-diagnostics}
  \fontsize{8}{9.5}\selectfont
  \setlength{\tabcolsep}{2pt}
  \begin{tabular}{lccccccccccc}
    \toprule
    Metric & Flowers & DTD & Pets & Cars & UCF101 & Caltech & Food101 & SUN397 & Aircraft & EuroSAT & \textbf{Avg.} \\
    \midrule
    \multicolumn{12}{c}{\textit{I. Class allocation}} \\
    \midrule
    \quad Data imbalance (TV, \%) & 20.11 & 0.00 & 0.69 & 3.71 & 6.30 & 27.85 & 0.00 & 0.00 & 0.66 & 5.56 & 6.49 \\
    \quad Mismatch (TV, \%) & 16.78 & 13.95 & 6.41 & 10.58 & 14.73 & 6.01 & 5.79 & 12.38 & 17.34 & 20.42 & 12.44 \\
    \quad History-future corr. ($\rho$) & 0.53 & 0.94 & 0.84 & 0.75 & 0.86 & 0.05 & 0.92 & 0.90 & 0.89 & 0.95 & 0.76 \\
    \cmidrule(lr){1-12}
    \quad ZS assignment acc. (\%) & 70.73 & 44.09 & 89.07 & 66.21 & 67.54 & \textbf{93.91} & 85.90 & 66.31 & 24.72 & 48.21 & 65.67 \\
    \qquad + HAD & \textbf{71.46} & \textbf{46.04} & \textbf{90.87} & \textbf{67.83} & \textbf{72.48} & 92.58 & \textbf{86.38} & \textbf{68.80} & \textbf{26.82} & \textbf{60.69} & \textbf{68.39} \\
    \midrule
    \multicolumn{12}{c}{\textit{II. Classifier construction}} \\
    \midrule
    \quad Pred. visual acc. (\%) & 73.57 & 46.28 & 89.62 & 68.26 & 73.96 & 93.47 & 84.16 & 68.75 & 26.31 & 62.81 & 68.72 \\
    \qquad + ACC & \textbf{74.79} & \textbf{48.35} & \textbf{91.01} & \textbf{69.89} & \textbf{75.10} & \textbf{94.12} & \textbf{85.32} & \textbf{70.23} & \textbf{26.73} & \textbf{65.49} & \textbf{70.10} \\
    \cmidrule(lr){1-12}
    \quad Final nearest angle ($^\circ$) & 18.4 & 18.7 & 14.4 & 14.8 & 22.1 & 27.6 & 20.1 & 21.4 & 13.1 & 11.9 & 18.3 \\
    \qquad + ACC & \textbf{37.9} & \textbf{44.4} & \textbf{31.0} & \textbf{26.3} & \textbf{41.0} & \textbf{51.4} & \textbf{40.9} & \textbf{39.4} & \textbf{24.5} & \textbf{30.5} & \textbf{36.8} \\
    \cmidrule(lr){1-12}
    \quad Oracle visual acc. (\%) & 83.84 & 58.22 & 85.17 & 68.60 & 80.73 & 86.94 & 82.88 & 67.57 & \textbf{37.56} & 77.40 & 72.89 \\
    \qquad + ACC & \textbf{86.16} & \textbf{62.53} & \textbf{87.87} & \textbf{72.67} & \textbf{83.74} & \textbf{90.47} & \textbf{84.46} & \textbf{71.37} & 36.96 & \textbf{82.15} & \textbf{75.84} \\
    \bottomrule
  \end{tabular}
\end{table}

\begin{table}[t]
\caption{
Full component ablation on the ten cross-dataset benchmarks.
All variants use CLIP ViT-B/16, the same CLIP prompt ensemble,
and paired seed-1 test streams. The first row is zero-shot CLIP; ``Visual'' denotes the accumulated
$P_t$-based visual classifier with standard row normalization.
Checkmarks indicate enabled HAD or ACC components.
Values are top-1 accuracy (\%), and Avg. is the unweighted mean
over datasets.
}
  \label{tab:component_full}
  \centering
  \fontsize{8}{9}\selectfont
  \setlength{\tabcolsep}{4pt}
  \begin{tabular}{ccc*{11}{c}}
    \toprule
    \shortstack{Visual $\boldsymbol W$} & HAD & ACC & Flowers & DTD & Pets & Cars & UCF & Cal. & Food & SUN & Air. & Euro. & Avg. \\
    \midrule
                 &              &              & 70.73 & 44.09 & 89.07 & 66.21 & 67.54 & 93.91 & 85.90 & 66.31 & 24.72 & 48.21 & 65.67 \\
    $\checkmark$ &              &              & 72.43 & 46.69 & 90.81 & 68.19 & 69.71 & 94.16 & 86.35 & 68.14 & 24.87 & 49.72 & 67.11 \\
    $\checkmark$ & $\checkmark$ &              & 73.97 & 48.11 & 91.44 & 69.84 & 74.62 & 93.96 & 86.70 & 70.12 & \textbf{27.36} & 63.43 & 69.96 \\
    $\checkmark$ &              & $\checkmark$ & 72.88 & 46.99 & 91.25 & 68.46 & 70.13 & \textbf{94.40} & 86.34 & 68.73 & 24.78 & 50.98 & 67.49 \\
    $\checkmark$ & $\checkmark$ & $\checkmark$ & \textbf{74.42} & \textbf{49.23} & \textbf{92.07} & \textbf{70.51} & \textbf{75.68} & 94.24 & \textbf{86.79} & \textbf{70.93} & 27.03 & \textbf{65.64} & \textbf{70.66} \\
    \bottomrule
  \end{tabular}
\end{table}
\begin{table}[t]
\caption{
Prompt robustness on the ten cross-dataset benchmarks using CLIP
ViT-B/16.
We compare a single vanilla template, the original CLIP template
ensemble, and GPT/CuPL class descriptions.
Within each prompt block, paired statistics-based methods share the
same text classifier and seed-1 test streams.
Values are top-1 accuracy (\%), Avg. is the unweighted mean, and
bold marks the best paired statistics-based method in each block.
}
  \label{tab:prompt-robustness}
  \centering
  \fontsize{8}{9.2}\selectfont
  \setlength{\tabcolsep}{7pt}
  \begin{tabular}{l*{11}{c}}
    \toprule
    Method & Flowers & DTD & Pets & Cars & UCF & Cal. & Food & SUN & Air. & Euro. & Avg. \\
    \midrule
    \multicolumn{12}{c}{\textit{Vanilla} (\texttt{a photo of a [class]})~\citep{radford2021clip}} \\
    \midrule
    CLIP & 67.15 & 44.39 & 88.01 & 65.29 & 65.00 & 92.94 & 85.41 & 62.59 & 23.79 & 41.44 & 63.60 \\
    TPT & 68.98 & 47.75 & 87.79 & 68.50 & 68.04 & 94.16 & 84.67 & 65.50 & 24.78 & 42.44 & 65.26 \\
    DiffTPT & 70.10 & 47.00 & 88.22 & 67.01 & 62.67 & 92.49 & 87.23 & 65.74 & 25.60 & 43.13 & 64.92 \\
    TDA & 69.87 & 46.16 & 88.74 & 66.68 & 68.62 & 93.43 & 85.93 & 65.99 & 24.36 & 53.02 & 66.28 \\
    \cmidrule(lr){1-12}
    BCA$^{\dagger}$ & 67.11 & 44.68 & 87.60 & 65.83 & 65.32 & 93.02 & 85.16 & 63.13 & 23.88 & 36.99 & 63.27 \\
    SCA$^{\dagger}$ & \textbf{73.57} & 48.17 & 89.13 & 67.43 & 69.65 & 93.39 & 85.61 & 67.41 & 24.99 & 54.63 & 67.40 \\
    PTA$^{\dagger}$ & 72.47 & 47.34 & 89.42 & 68.46 & 69.89 & \textbf{94.08} & 85.93 & 67.19 & 24.93 & 56.35 & 67.61 \\
    \method{} & 73.00 & \textbf{48.58} & \textbf{90.57} & \textbf{70.36} & \textbf{72.56} & 93.10 & \textbf{86.77} & \textbf{69.99} & \textbf{26.43} & \textbf{62.99} & \textbf{69.44} \\
    \midrule
    \multicolumn{12}{c}{\textit{CLIP Templates}~\citep{radford2021clip}} \\
    \midrule
    CLIP$^{\dagger}$ & 70.73 & 44.09 & 89.07 & 66.21 & 67.54 & 93.91 & 85.90 & 66.31 & 24.72 & 48.21 & 65.67 \\
    TDA$^{\dagger}$ & 71.21 & 44.86 & 89.67 & 67.43 & 70.55 & 94.08 & 86.14 & 67.84 & 25.32 & 61.75 & 67.89 \\
    \cmidrule(lr){1-12}
    BCA$^{\dagger}$ & 70.44 & 44.21 & 88.85 & 66.32 & 67.88 & 93.96 & 85.92 & 66.50 & 25.20 & 49.57 & 65.89 \\
    SCA$^{\dagger}$ & 74.26 & 48.40 & 90.11 & 67.72 & 71.11 & 93.75 & 86.06 & 68.96 & 25.14 & 49.58 & 67.51 \\
    PTA$^{\dagger}$ & \textbf{74.91} & 47.22 & 91.33 & 68.65 & 73.22 & \textbf{94.65} & 86.34 & 69.12 & 25.77 & 61.36 & 69.26 \\
    \method{} & 74.42 & \textbf{49.23} & \textbf{92.07} & \textbf{70.51} & \textbf{75.68} & 94.24 & \textbf{86.79} & \textbf{70.93} & \textbf{27.03} & \textbf{65.64} & \textbf{70.66} \\
    \midrule
    \multicolumn{12}{c}{\textit{GPT/CuPL Class Descriptions}~\citep{zhang2024dpe,zhou2025bca}} \\
    \midrule
    CLIP & 72.76 & 53.25 & 90.19 & 65.95 & 66.69 & 94.24 & 85.85 & 67.93 & 27.21 & 53.60 & 67.77 \\
    TDA & 74.02 & 54.61 & 90.95 & 66.80 & 69.79 & 94.48 & 86.12 & 68.92 & 28.59 & 54.88 & 68.92 \\
    DPE & 75.07 & 54.20 & 91.14 & 67.31 & 70.44 & 94.81 & 86.17 & 70.07 & 28.95 & 55.79 & 69.40 \\
    \cmidrule(lr){1-12}
    BCA$^{\dagger}$ & 72.96 & 53.43 & 90.35 & 66.75 & 67.70 & 94.44 & 85.93 & 68.35 & 28.47 & 56.65 & 68.50 \\
    SCA$^{\dagger}$ & 76.65 & \textbf{56.32} & 91.63 & 67.47 & 69.92 & 94.20 & 86.03 & 70.18 & 28.50 & 57.17 & 69.81 \\
    PTA$^{\dagger}$ & 77.18 & 55.61 & 91.47 & 67.94 & 70.82 & \textbf{94.93} & 86.40 & 70.56 & 28.65 & 54.67 & 69.82 \\
    \method{} & \textbf{77.22} & 55.20 & \textbf{92.48} & \textbf{70.00} & \textbf{72.80} & 94.44 & \textbf{86.76} & \textbf{72.01} & \textbf{30.24} & \textbf{59.93} & \textbf{71.11} \\
    \bottomrule
  \end{tabular}
\end{table}

\subsection{Dataset-Wise Mechanism Diagnostics}
\label{app:mechanism-diagnostics}
We report the dataset-wise statistics underlying the mechanism
analysis in Figure~\ref{fig:mechanism-stream}.
The diagnostics are separated into class allocation and classifier
construction to match the two failure modes studied in the paper. For class allocation, data imbalance \(\mathrm{TV}(\pi,u)
=
\frac12\|\pi-u\|_1.\) measures the total-variation
distance between the empirical label distribution and the uniform
distribution, while prediction bias \(\mathrm{TV}(\bar p,\pi)
=
\frac12\|\bar p-\pi\|_1\) measures the distance between
the mean zero-shot response and the empirical label distribution (denoted as Mismatch). The history–future correlation is computed within each dataset across classes using first-half raw zero-shot responses and second-half prediction excess. The allocation-accuracy comparison is a zero-shot-only diagnostic using the same corrected-history update as HAD, while removing the visual-classifier branch to isolate the effect of historical regulation.
For classifier construction, all paired comparisons use identical class assignments.
Predicted-allocation rows evaluate the visual classifier without
text-logit fusion. For oracle visual accuracy, the classifier used to predict sample \(t\) is constructed only from ground-truth assignments of preceding samples \(1,\ldots,t-1\); the current label \(y_t\) is never used before prediction. This allows the contribution of ACC to classifier construction to
be examined independently of HAD. 
Figure~\ref{fig:distribution-profiles-all10} shows the class-wise response
mismatch across all ten datasets; the corresponding temporal and
classifier-construction diagnostics are reported in Table~\ref{tab:mechanism-diagnostics}.

\subsection{Prompt Robustness}
\label{app:prompt}
To further examine the robustness of UTA to different textual representations, we evaluate its performance under three prompt constructions with increasing levels of prompt engineering: a single vanilla template, the original CLIP template ensemble, and GPT/CuPL class descriptions. As shown in Table~\ref{tab:prompt-robustness}, UTA consistently achieves the strongest average performance across all three settings, reaching 69.44\%, 70.66\%, and 71.11\%, respectively.  
A notable observation is that the performance of several adaptation methods varies considerably with the prompt construction. In contrast, UTA consistently improves over the corresponding zero-shot CLIP baseline and the paired statistics-based methods across all three settings. In particular, UTA remains effective even with the single vanilla template, while further benefiting from richer textual representations. These results indicate that the proposed allocation debiasing and classifier construction mechanisms do not rely on a specific prompt ensemble or externally generated class descriptions.

\subsection{Component Ablations}
\label{app:component-ablation}
We provide the full per-dataset results corresponding to the
main-text component ablation.
All variants are evaluated on identical ViT-B/16 test streams and
use the same CLIP prompt ensemble.
The first row is the pure zero-shot CLIP baseline.
The second row adds the accumulated visual classifier constructed
from $P_t$ using standard row normalization, while disabling both
HAD and ACC.
The remaining rows enable HAD, ACC, or both on top of this common
visual-classifier baseline. Table~\ref{tab:component_full} shows that HAD provides the larger individual gain, increasing the macro average from 67.11\% to 69.96\%. ACC alone gives a smaller improvement to 67.49\%, while adding ACC on top of HAD further raises the average to 70.66\% and improves nine of the ten datasets. 

\subsection{Plug-in Transfer to Existing Methods}
\label{app:component-transfer}
We further examine whether the two UTA components can be integrated
into existing TTA pipelines without replacing their native adaptation
mechanisms. All paired comparisons use matched seed-1 streams and the same
CLIP prompt ensemble. For the statistics-based methods BCA, SCA, and PTA, we integrate
both HAD and ACC.
HAD corrects the logits entering each method's allocation or
prediction pathway, while ACC conditions its visual-classifier
readout without modifying the native state updates.
For TDA, ADAPT, DPE, and TCA, only HAD is transferred because their
internal representations do not expose the same accumulated
class-state structure required by ACC. 

Table~\ref{tab:uta-transfer-full} shows that all paired baselines
benefit in macro-average accuracy after the corresponding UTA
components are introduced. The gains across heterogeneous adaptation mechanisms support the
use of HAD and ACC as lightweight plug-in components rather than
as operations specific to the proposed base classifier.

\subsection{Backbone Transfer to CLIP ResNet-50}
\label{app:rn50-cross-dataset}
We evaluate whether UTA transfers beyond the ViT-B/16 backbone used in the main experiments. Without modifying the UTA update rules, we replace the CLIP visual encoder with ResNet-50 and follow the prompt protocol used by PTA. As shown in Table~\ref{tab:cross-dataset-rn50}, UTA achieves the highest average among the compared backpropagation-free methods and improves over PTA on seven of the ten cross-dataset benchmarks.

\begin{table}[t]
  \setlength{\belowcaptionskip}{3pt}
\caption{
Transfer of UTA components to existing TTA methods on the ten
cross-dataset benchmarks.
BCA, SCA, and PTA receive both HAD and ACC, whereas TDA, ADAPT,
DPE, and TCA receive HAD only.
All paired rows use CLIP ViT-B/16, matched seed-1 streams, and the
same CLIP prompt ensemble.
Values are top-1 accuracy (\%); Avg. is the unweighted mean over
datasets.
The insertion configuration for each baseline is selected by its
ten-dataset mean and then fixed across datasets.
}
  \label{tab:uta-transfer-full}
  \centering
  \fontsize{8}{9.2}\selectfont
  \setlength{\tabcolsep}{4pt}
  \begin{tabular}{lccccccccccc}
    \toprule
    Method & Flowers & DTD & Pets & Cars & UCF101 & Caltech & Food101 & SUN397 & Aircraft & EuroSAT & Average \\
    \midrule
    BCA & 70.44 & 44.21 & 88.85 & 66.32 & 67.88 & 93.96 & 85.92 & 66.50 & 25.20 & 49.57 & 65.89 \\
    \quad +UTA & 71.09 & 46.22 & 90.68 & 67.33 & 72.61 & 92.62 & 85.80 & 68.34 & 27.81 & 60.15 & \textbf{68.26} \\
    \midrule
    SCA & 74.26 & 48.40 & 90.11 & 67.72 & 71.11 & 93.75 & 86.06 & 68.96 & 25.14 & 49.58 & 67.51 \\
    \quad +UTA & 73.61 & 48.76 & 91.85 & 70.28 & 75.10 & 92.41 & 86.50 & 70.45 & 26.31 & 63.57 & \textbf{69.88} \\
    \midrule
    PTA & 74.91 & 47.22 & 91.33 & 68.65 & 73.22 & 94.65 & 86.34 & 69.12 & 25.77 & 61.36 & 69.26 \\
    \quad +UTA & 75.31 & 48.58 & 91.93 & 70.74 & 75.84 & 94.36 & 86.81 & 71.12 & 27.54 & 61.78 & \textbf{70.40} \\
    \midrule
    TDA & 71.21 & 44.86 & 89.67 & 67.43 & 70.55 & 94.08 & 86.14 & 67.84 & 25.32 & 61.75 & 67.89 \\
    \quad +UTA & 71.74 & 47.46 & 89.86 & 68.34 & 73.65 & 93.55 & 86.24 & 69.03 & 26.88 & 60.63 & \textbf{68.74} \\
    \midrule
    ADAPT & 73.04 & 47.04 & 91.36 & 69.01 & 70.63 & 93.23 & 85.56 & 69.08 & 24.93 & 64.41 & 68.83 \\
    \quad +UTA & 73.12 & 46.39 & 91.96 & 70.35 & 74.09 & 91.85 & 86.05 & 70.29 & 27.03 & 62.67 & \textbf{69.38} \\
    \midrule
    DPE & 72.51 & 45.57 & 90.19 & 68.05 & 72.91 & 94.85 & 86.47 & 68.35 & 26.55 & 57.32 & 68.28 \\
    \quad +UTA & 73.20 & 46.75 & 91.20 & 68.66 & 73.54 & 94.77 & 86.66 & 69.38 & 26.79 & 63.17 & \textbf{69.41} \\
    \midrule
    TCA & 73.08 & 44.03 & 89.07 & 65.54 & 69.28 & 93.87 & 84.61 & 67.03 & 24.51 & 66.63 & 67.77 \\
    \quad +UTA & 73.65 & 46.87 & 90.79 & 66.67 & 73.86 & 94.12 & 85.72 & 69.00 & 27.30 & 67.53 & \textbf{69.55} \\
    \bottomrule
  \end{tabular}
\end{table}

\begin{table}[t]
  \setlength{\belowcaptionskip}{2pt}
\caption{
Cross-dataset generalization with CLIP ResNet-50.
Values are top-1 accuracy (\%) on the ten benchmarks and their
unweighted mean.
}
  \label{tab:cross-dataset-rn50}
  \centering
  \fontsize{8}{10}\selectfont
  \setlength{\tabcolsep}{4pt}
  \begin{tabular}{lccccccccccc}
    \toprule
    Method & Flowers & DTD & Pets & Cars & UCF & Cal. & Food & SUN & Air. & Euro. & Avg. \\
    \midrule
    CLIP~\citep{radford2021clip}
      & 66.10 & 42.20 & 85.83 & 56.55 & 61.41 & 87.91 & 76.34 & 61.11 & 17.22 & 37.42 & 59.21 \\
    \midrule
    \noalign{\vskip -1.5pt}
    \multicolumn{12}{c}{\textit{Backpropagation-Based Test-Time Adaptation}} \\[-1.5pt]
    \midrule
    TPT~\citep{shu2022tpt}
      & 62.69 & 40.84 & 84.49 & 58.46 & 60.82 & 87.02 & 74.88 & 61.46 & 17.58 & 28.33 & 57.66 \\
    DiffTPT~\citep{feng2023difftpt}
      & 63.53 & 40.72 & 83.40 & 60.71 & 62.67 & 86.89 & 79.21 & 62.72 & 17.60 & 41.04 & 59.85 \\
    DPE~\citep{zhang2024dpe}
      & 67.60 & 50.18 & 85.97 & 59.26 & 61.98 & 90.83 & 77.83 & 64.23 & 19.80 & 41.67 & 61.93 \\
    \midrule
    \noalign{\vskip -1.5pt}
    \multicolumn{12}{c}{\textit{Backpropagation-Free Test-Time Adaptation}} \\[-1.5pt]
    \midrule
    TDA~\citep{karmanov2024tda}
      & \textbf{68.70} & 43.62 & 86.15 & 57.39 & 63.81 & \textbf{89.70} & 77.74 & 62.37 & 17.40 & 41.23 & 60.81 \\
    ADAPT~\citep{zhang2025adapt}
      & 67.97 & 45.57 & 87.76 & 59.68 & 63.49 & 88.24 & 76.35 & 63.77 & 17.22 & 47.44 & 61.75 \\
    \midrule
    BCA~\citep{zhou2025bca}
      & 66.26 & 42.38 & 85.45 & 58.13 & 61.80 & 87.75 & 77.39 & 61.36 & 17.28 & 29.04 & 58.68 \\
    SCA~\citep{guan2025sca}
      & 67.72 & \textbf{46.69} & 86.43 & 59.23 & 66.03 & 88.40 & 76.72 & 63.17 & 17.01 & 48.51 & 61.99 \\
    PTA~\citep{huang2026pta}
      & 68.49 & 44.98 & 86.67 & 59.35 & 66.43 & 88.64 & 76.83 & 62.86 & 17.44 & \textbf{51.63} & 62.33 \\
    \method{}
      & 68.25 & 46.51 & \textbf{88.74} & \textbf{61.04} & \textbf{68.38} & 88.07 & \textbf{78.19} & \textbf{65.47} & \textbf{18.93} & 49.01 & \textbf{63.26} \\
    \bottomrule
  \end{tabular}
\end{table}

\subsection{Robustness to test-stream ordering.}\label{app:seed} Since online adaptation may be affected by the arrival order of test samples, we further examine the sensitivity of our method to random stream permutations. Specifically, three test streams are independently generated with different random seeds while keeping all other settings unchanged. As shown in Table~\ref{tab:seed}, the performance remains highly consistent across different sequences, yielding average accuracies of 70.66\%, 70.63\%, and 70.58\%, respectively. The resulting mean accuracy is 70.62\%, with a standard deviation of only 0.04 across the ten datasets. Even at the dataset level, the variation remains small, indicating that the proposed adaptation is robust to ordinary changes in test-sample ordering rather than relying on a favorable stream arrangement.

\subsection{Results on non-IID test streams.}\label{app:iid} We further evaluate robustness under strongly class-correlated test streams following the protocol of PTA. Test sequences are generated using a Dirichlet distribution, where the concentration parameter \(\gamma\) controls the degree of non-IIDness, with smaller values inducing stronger class concentration. We consider \(\gamma=0.1\), \(0.01\), and \(0.001\), together with the more challenging Separate setting in which classes arrive sequentially. As reported in Table~\ref{tab:noniid-lambda50}, our method consistently outperforms PTA across all four configurations, improving the average accuracy from 67.29\% to 68.95\%, 66.79\% to 67.90\%, and 66.65\% to 67.63\% as \(\gamma\) decreases from 0.1 to 0.001. The advantage is also retained under the extreme Separate setting, achieving 67.22\% compared with 66.33\% for PTA. These results indicate that the proposed adaptation remains effective even when historical observations are strongly biased toward recently occurring classes, supporting its robustness to temporally correlated test distributions.

\begin{table}[H]
  \caption{Robustness to test-stream ordering. Accuracy (\%) over three independently shuffled test sequences on the 10 cross-domain datasets, generated with random seeds 1, 2, and 3, respectively. The mean and standard deviation are reported across the three sequences. The consistently small variance indicates that the proposed method is insensitive to random test-stream ordering.}
  \label{tab:seed}
  \centering
  \fontsize{8}{9}\selectfont
  \setlength{\tabcolsep}{6pt}
  \renewcommand{\arraystretch}{1.2}
  \begin{tabular}{l*{11}{c}}
    \toprule
    Sequence & Flowers & DTD & Pets & Cars & UCF & Cal. & Food & SUN & Air. & Euro. & Avg. \\
    \midrule
    Seq.~1 & 74.42 & 49.23 & 92.07 & 70.51 & 75.68 & 94.24 & 86.79 & 70.93 & 27.03 & 65.64 & 70.66 \\
    Seq.~2 & 74.67 & 47.87 & 92.12 & 69.95 & 76.29 & 93.83 & 86.99 & 70.90 & 27.54 & 66.09 & 70.63 \\
    Seq.~3 & 74.83 & 48.82 & 91.82 & 70.53 & 75.34 & 93.79 & 86.88 & 70.73 & 26.82 & 66.23 & 70.58 \\
    \midrule
    \textbf{Mean} & 74.64 & 48.64 & 92.01 & 70.33 & 75.77 & 93.96 & 86.89 & 70.85 & 27.13 & 65.99 & 70.62 \\
    \textbf{Std.} & 0.20 & 0.70 & 0.16 & 0.33 & 0.48 & 0.25 & 0.10 & 0.11 & 0.37 & 0.31 & 0.04 \\
    \bottomrule
  \end{tabular}
\end{table}

\begin{table}[H]
  \caption{Performance under non-IID test streams. Accuracy (\%) on ImageNet and 10 cross-domain datasets under different degrees of class-correlated test streams. Following PTA, non-IID streams are constructed using a Dirichlet distribution with \(\gamma\in\{0.1,0.01,0.001\}\), where smaller \(\gamma\) indicates stronger non-IIDness. Separate denotes the extreme setting in which samples from different classes arrive sequentially. For a fair comparison, we adopt the prompt templates described in the original CLIP~\citep{radford2021clip}, where $\dagger$ denotes results reproduced using the officially released code. The best result in each setting is shown in \textbf{bold.}}
  \label{tab:noniid-lambda50}
  \centering
  \fontsize{8}{9}\selectfont
  \setlength{\tabcolsep}{3pt}
  \renewcommand{\arraystretch}{1.18}
  \begin{tabular}{@{}cl*{12}{c}@{}}
    \toprule
    Scenario & Method & ImageNet & Flowers & DTD & Pets & Cars & UCF & Cal. & Food & SUN & Air. & Euro. & Avg. \\
    \midrule
    -- & CLIP$^{\dagger}$ & 66.75 & 70.73 & 43.44 & 89.10 & 65.58 & 67.49 & 93.31 & 85.91 & 62.55 & 24.78 & 48.38 & 65.27 \\
    \midrule
    \textit{Low} & PTA$^{\dagger}$ & 68.07 & 72.67 & 44.21 & 90.46 & 67.58 & 71.08 & 93.42 & 86.18 & 66.03 & 22.17 & 58.34 & 67.29 \\
    ($\gamma=0.1$) & \method{} & \textbf{70.22} & \textbf{74.11} & \textbf{47.40} & \textbf{91.40} & \textbf{69.05} & \textbf{72.06} & \textbf{93.51} & \textbf{86.29} & \textbf{68.44} & \textbf{25.61} & \textbf{60.38} & \textbf{68.95} \\
    \midrule
    \textit{Medium} & PTA$^{\dagger}$ & 68.22 & 72.77 & 44.32 & 90.07 & 67.39 & 70.38 & \textbf{93.37} & \textbf{85.56} & 65.97 & 22.20 & 54.49 & 66.79 \\
    ($\gamma=0.01$) & \method{} & \textbf{69.50} & \textbf{74.14} & \textbf{46.08} & \textbf{90.86} & \textbf{68.52} & \textbf{71.16} & 93.19 & 85.36 & \textbf{67.31} & \textbf{25.22} & \textbf{55.60} & \textbf{67.90} \\
    \midrule
    \textit{High} & PTA$^{\dagger}$ & 68.28 & 73.26 & 44.59 & 89.63 & 66.92 & 69.77 & 93.16 & \textbf{85.11} & 65.65 & 22.61 & 54.22 & 66.65 \\
    ($\gamma=0.001$) & \method{} & \textbf{68.76} & \textbf{74.40} & \textbf{45.93} & \textbf{91.00} & \textbf{68.21} & \textbf{70.65} & \textbf{93.18} & 84.85 & \textbf{66.57} & \textbf{25.12} & \textbf{55.28} & \textbf{67.63} \\
    \midrule
    \multirow{2}{*}{\textit{Separate}} & PTA$^{\dagger}$ & 68.23 & 72.66 & 45.05 & 89.37 & 66.97 & 70.04 & \textbf{93.51} & \textbf{84.96} & 65.49 & 22.50 & \textbf{50.89} & 66.33 \\
      & \method{} & \textbf{68.60} & \textbf{74.37} & \textbf{46.22} & \textbf{90.61} & \textbf{68.24} & \textbf{70.82} & 93.30 & 84.74 & \textbf{66.31} & \textbf{25.44} & 50.72 & \textbf{67.22} \\
    \bottomrule
  \end{tabular}
\end{table}

{

\subsection{Caltech101: A Failure Case of History-Guided Allocation}
\label{app:101}
Caltech101 provides a useful failure case for HAD. It is relatively easy for
CLIP, with $93.91\%$ zero-shot accuracy, while its response-mismatch TV is
only $6.01\%$ and its history--future correlation is $\rho=0.05$. Thus, the
limitation is not class imbalance alone: the historical soft responses provide
little evidence of a persistent cross-class preference. In the zero-shot-only,
past-only diagnostic, cumulative HAD reduces allocation accuracy to $92.58\%$.
Under the same single-view protocol, DLAE reduces the Caltech101 accuracy from
$93.91\%$ to $91.24\%$, while HAD reduces it to $92.58\%$. This comparison suggests that
statistics-based correction is limited when cross-class response bias is weak
or difficult to identify. We next evaluate two simple mitigation strategies. All variants use the same
CLIP backbone, prompt ensemble, paired seed-1 stream, and hard allocation
($k=1$). Allocation accuracy is measured before ACC and text--visual fusion;
final fused accuracy is measured after enabling ACC and fusion. We report
$\Delta_{\mathrm{ZS}}=A_{\mathrm{final}}-A_{\mathrm{ZS}}$, where
$A_{\mathrm{ZS}}=93.91\%$. 

As shown in Table~\ref{tab:caltech-history}, EMA history $\boldsymbol M_t = (1-\alpha)\boldsymbol M_{t-1} + \alpha \boldsymbol q_t$ partially recovers the
allocation loss caused by cumulative correction, but does not fully restore
the zero-shot result. We also test correction attenuation by keeping the cumulative historical state
fixed and varying $\lambda$ in
$z_t^{\mathrm{text}}-\lambda\boldsymbol\gamma_t$ from
Eq.~\ref{eq:routing-control}. The results are reported in
Table~\ref{tab:caltech-strength}. The correction-strength sweep shows that weaker correction reduces the
allocation degradation, while the final fused accuracy is non-monotonic and
peaks at an intermediate strength. Together, the two ablations show that the
Caltech101 failure can be mitigated. We therefore
retain cumulative HAD as the default hyperparameter-free formulation and treat
EMA history or attenuated correction as optional robustness mechanisms.

\begin{table}[t]
  
  \centering
  \fontsize{8}{9}\selectfont
  \setlength{\tabcolsep}{10pt}
  \renewcommand{\arraystretch}{1.2}
  \caption{{History smoothing as a mitigation for the Caltech101 failure case.
  Allocation accuracy is measured before ACC and text--visual fusion, while
  final fused accuracy uses ACC and fusion.}}
  \label{tab:caltech-history}
  \begin{tabular}{lccc}
    \toprule
    History update & Allocation acc. (\%) & Final fused acc. (\%) & $\Delta_{\mathrm{ZS}}$ (pp) \\
    \midrule
    ZS allocation (CLIP)
      & 93.91 & 94.40 & +0.49 \\
    Cumulative HAD
      & 92.58 & 94.24 & +0.32 \\
    EMA-HAD ($\alpha=0.05$)
      & 93.06 & 94.28 & +0.37 \\
    \bottomrule
  \end{tabular}
\end{table}

\begin{table}[t]
  
  \centering
  \fontsize{8}{9}\selectfont
  \setlength{\tabcolsep}{10pt}
  \renewcommand{\arraystretch}{1.18}
  \caption{{Correction-strength attenuation as a mitigation for the Caltech101
  failure case. The historical state is cumulative in every row; only
  $\lambda$ is varied.}}
  \label{tab:caltech-strength}
  \begin{tabular}{lccc}
    \toprule
    Correction strength $\lambda$ & Allocation acc. (\%) & Final fused acc. (\%) & $\Delta_{\mathrm{ZS}}$ (pp) \\
    \midrule
    $0$ (no correction)
      & 93.91 & 94.40 & +0.49 \\
    $0.20$
      & 93.75 & 94.44 & +0.53 \\
    $0.50$
      & 93.51 & 94.36 & +0.45 \\
    $0.75$
      & 93.35 & 94.60 & +0.69 \\
    $1.00$
      & 92.58 & 94.24 & +0.32 \\
    \bottomrule
  \end{tabular}
\end{table}

\subsection{Prediction-fusion control.}
\label{app:fusion}
We further examine whether the contribution of the visual branch can be
controlled without changing the online ACC state update. Let
$p_t=\max_c\operatorname{softmax}(z_t^{\mathrm{text}})_c$ denote the
confidence of the corrected text branch. The confidence-threshold controller
uses $\lambda_t^{\mathrm{v}}=0.5$ when $p_t\ge 0.6$ and
$\lambda_t^{\mathrm{v}}=1$ otherwise. The temporal controller uses
$\lambda_t^{\mathrm{v}}=t/(t+C)$, where $C$ is the number of classes. All
controllers are evaluated on the original stored seed-1 streams, and Avg. is
the unweighted mean over the ten datasets. The confidence-threshold controller obtains the highest average accuracy at
$70.70\%$, compared with $70.66\%$ for fixed fusion and $70.65\%$ for the
temporal gate. The small margin suggests that the final prediction is only
weakly sensitive to these lightweight fusion controls, so we retain fixed
fusion for the main formulation. The results are provided in Table~\ref{apptab:fusion}.

\begin{table*}[t]
  
  \centering
  \fontsize{8}{9}\selectfont
  \setlength{\tabcolsep}{3.5pt}
  \renewcommand{\arraystretch}{1.1}
  \caption{{Prediction-fusion control on the original ten-dataset streams. The
  threshold controller uses $\lambda_t^{\mathrm{v}}=0.5$ when text
  confidence is at least $0.6$ and $\lambda_t^{\mathrm{v}}=1$ otherwise.}}
\label{apptab:fusion}

  \begin{tabular}{l*{11}{c}}
    \toprule
    Method
      & Flowers & DTD & Pets & Cars & UCF
      & Cal. & Food & SUN & Air. & Euro. & Avg. \\
    \midrule
    Text-only
      & 71.46 & 46.04 & 90.87 & 67.83 & 72.48
      & 92.58 & 86.38 & 68.80 & 26.82 & 60.69
      & 68.39 \\

    Fixed fusion ($\lambda_t^{\mathrm{v}}=0.25$)
      & 73.61 & 48.64 & 91.99 & 69.72 & 74.91
      & 94.16 & 87.25 & 70.66 & 26.91 & 65.04
      & 70.29 \\

    Fixed fusion ($\lambda_t^{\mathrm{v}}=0.5$)
      & 73.97 & 49.11 & 91.93 & 70.25 & 75.26
      & 94.24 & 87.19 & \textbf{71.02} & 27.09 & 65.42
      & 70.55 \\

    Fixed fusion ($\lambda_t^{\mathrm{v}}=0.75$)
      & 74.14 & 49.00 & 91.93 & 70.44 & 75.55
      & 94.20 & 87.01 & 71.00 & 27.09 & 65.37
      & 70.57 \\

    Fixed fusion ($\lambda_t^{\mathrm{v}}=1$)
      & 74.42 & 49.23 & \textbf{92.07} & 70.51 & \textbf{75.68}
      & 94.24 & 86.79 & 70.93 & 27.03 & 65.64
      & 70.66 \\

    Fixed fusion ($\lambda_t^{\mathrm{v}}=1.5$)
      & 74.67 & 48.88 & 91.88 & 70.46 & 75.50
      & \textbf{94.32} & 86.55 & 70.86 & 27.06 & 65.62
      & 70.58 \\

    Fixed fusion ($\lambda_t^{\mathrm{v}}=2$)
      & \textbf{74.75} & 48.94 & 91.77 & 70.49 & 75.50
      & 94.28 & 86.33 & 70.81 & \textbf{27.15} & 65.53
      & 70.55 \\

    Confidence threshold ($\tau=0.6$)
      & 74.26 & \textbf{49.41} & \textbf{92.07} & \textbf{70.60}
      & 75.50 & 94.20 & 87.11 & 71.01 & 27.06
      & \textbf{65.83} & \textbf{70.70} \\

    Temporal gate ($t/(t+C)$)
      & 74.42 & 49.23 & \textbf{92.07} & 70.54 & 75.63
      & 94.16 & 86.80 & 70.93 & 27.09 & 65.64
      & 70.65 \\
    \bottomrule
  \end{tabular}
  
\end{table*}

\subsection{Full results of ACC Calibration Ablation.}
\label{app:acc_alter}
We compared alternative calibrations for the ACC readout under oracle
class assignments. All variants use identical ground-truth assignments and
accumulated class states; only the calibration applied before classifier
construction is changed. Table~\ref{tab:acc-alternative-oracle-visual}
reports the full results of visual-only accuracy in the upper panel and fused top-1 accuracy in the lower panel. 

\begin{table*}[t]
  
  \centering
  \fontsize{8}{9}\selectfont
  \setlength{\tabcolsep}{4pt}
  \caption{{Alternative ACC calibrations under oracle allocation on the ten
  cross-dataset benchmarks.}
  \label{tab:acc-alternative-oracle-visual}}
  \begin{tabular}{l*{11}{c}}
    \toprule
    \multicolumn{12}{c}{\textit{I. Visual-only accuracy}} \\
    Calibration & Flowers & DTD & Pets & Cars & UCF & Cal. & Food & SUN & Air. & Euro. & Avg. \\
    \midrule
    Standard
      & 83.84 & 58.22 & 85.17 & 68.60 & 80.73 & 86.94
      & 82.88 & 67.57 & \textbf{37.56} & 77.40 & 72.89 \\
    Coordinate RMS
      & 84.71 & 60.35 & 86.22 & 69.90 & 82.36 & 89.11
      & 83.44 & 69.21 & 36.29 & 79.91 & 74.15 \\
    Mean centering
      & 25.09 & 18.74 & 25.35 & 15.62 & 32.88 & 43.45
      & 46.19 & 31.36 & 7.44 & 37.41 & 28.35 \\
    Variance normalization
      & 31.63 & 42.67 & 43.20 & 27.78 & 57.76 & 74.97
      & 59.63 & 52.64 & 10.74 & 56.85 & 45.79 \\
    ACC
      & \textbf{86.16} & \textbf{62.53} & \textbf{87.87}
      & \textbf{72.67} & \textbf{83.74} & \textbf{90.47}
      & \textbf{84.46} & \textbf{71.37} & 36.96
      & \textbf{82.15} & \textbf{75.84} \\
    \bottomrule

    \addlinespace[8pt]

    \toprule
    \multicolumn{12}{c}{\textit{II. Fused top-1 accuracy}} \\
    Calibration & Flowers & DTD & Pets & Cars & UCF & Cal. & Food & SUN & Air. & Euro. & Avg. \\
    \midrule
    Standard
      & 82.10 & 61.41 & 90.98 & 73.49 & 82.08 & 89.94
      & 86.30 & 71.43 & 35.37 & 77.99 & 75.11 \\
    Coordinate RMS
      & 83.97 & 63.38 & 90.99 & 74.12 & 83.46 & 91.77
      & 86.15 & 72.49 & 35.35 & 80.52 & 76.22 \\
    Mean centering
      & 28.66 & 21.87 & 38.16 & 24.49 & 39.49 & 48.92
      & 58.07 & 39.37 & 9.36 & 38.42 & 34.68 \\
    Variance normalization
      & 38.73 & 45.80 & 57.67 & 37.11 & 63.28 & 82.27
      & 70.10 & 58.71 & 12.78 & 58.90 & 52.54 \\
    ACC
      & \textbf{86.68} & \textbf{64.83} & \textbf{91.55}
      & \textbf{75.69} & \textbf{84.88} & \textbf{93.02}
      & \textbf{86.47} & \textbf{73.77} & \textbf{36.33}
      & \textbf{82.77} & \textbf{77.60} \\
    \bottomrule
  \end{tabular}
\end{table*}

\subsection{Online Computational Cost}
\label{app:flops}
We further quantify the online computational cost of \method{} on ImageNet-1K with
CLIP ViT-B/16. The number of classes and feature dimensions are
$C=1000$ and $D=512$, respectively. HAD maintains only the
$C$-dimensional historical response vector $\boldsymbol M_t$ and performs
correction, softmax, and history updates in $O(C)$ time. ACC maintains
$\boldsymbol P_t\in\mathbb{R}^{C\times D}$ and
$\boldsymbol G_t\in\mathbb{R}^{D}$, requiring $O(CD)$ operations for
coordinate scaling, row normalization, and visual readout. The results are reported in Table~\ref{tab:flops-breakdown}.

\begin{table}[t]
  
  \centering
  \fontsize{8}{9}\selectfont
  \setlength{\tabcolsep}{6pt}
  \caption{{Online computational cost on ImageNet-1K with CLIP ViT-B/16.
  FLOPs are estimated with one multiply--add counted as two FLOPs, and each
  element-wise nonlinear operation is counted once per scalar. Throughput is
  measured on a single NVIDIA RTX 5090 GPU with batch size 1; percentages are
  relative to zero-shot CLIP.}}
  \label{tab:flops-breakdown}
  \renewcommand{\arraystretch}{1.18}

  \begin{tabular}{lcccc}
    \toprule
    Component & State or operation & Complexity & FLOPs/image & Throughput (FPS) \\
    \midrule
    CLIP ViT-B/16 encoder
      & Frozen image encoder
      & --
      & $\approx 17.6$G & 190.6 (100\%) (CLIP zs) \\
    \midrule
    HAD
      & $\boldsymbol M_t\in\mathbb{R}^{C}$
      & $O(C)$
      & $<0.02$M & 186.4 (98\%) (CLIP+HAD) \\
    ACC state update
      & $\boldsymbol P_t\in\mathbb{R}^{C\times D}$,
        $\boldsymbol G_t\in\mathbb{R}^{D}$
      & $O(CD)$
      & $\approx 1.5$--$1.6$M & -- \\
    ACC visual readout
      & $\boldsymbol W_t\boldsymbol f_t$
      & $O(CD)$
      & $1.024$M & 184.2 (97\%) (CLIP+ACC)\\
    \midrule
    HAD + ACC
      & $\boldsymbol M_t,\boldsymbol P_t,\boldsymbol G_t$
      & $O(CD)$
      & $\approx 2.5$--$2.6$M & 181.1 (95\%) (UTA) \\
    \bottomrule
  \end{tabular}
\end{table}

}
{
\subsection{{HAD versus DLAE logit adjustment.}}
\label{app:dlae}
To verify the advantages of using soft prediction in HAD, we compare HAD with the recent Dynamic Logits Adjustment and Exploration (DLAE) method~\cite{wu2026dlae}. DLAE uses raw top-1 pseudo-labels to update its per-class statistics and directly adjusts the prediction logits. The original DLAE implementation uses 64 augmented views for each test image. To isolate the effect of the logit-adjustment strategy from the benefit of multi-view augmentation, we evaluate both DLAE and HAD using the same single-view setting for a fair comparison. This controlled comparison focuses on the difference between hard top-1-based regulation and HAD’s soft prediction-based regulation. The results are reported in Table~\ref{tab:had-vs-dlae}.

\begin{table}[t]
  
  \centering
  \fontsize{8}{9}\selectfont
  \setlength{\tabcolsep}{3pt}
  \caption{{Comparison between DLAE logit adjustment and HAD on the ten cross-dataset benchmarks. 
  The first three rows isolate the correction mechanisms; the last two rows
  report the complete adaptation methods. For a fair comparison, we adopt the prompt templates described in the original CLIP~\citep{radford2021clip}, where $\dagger$ denotes results reproduced using the officially released code.}}
  \label{tab:had-vs-dlae}
  \begin{tabular}{l*{11}{c}}
    \toprule
    Method & Flowers & DTD & Pets & Cars & UCF & Cal. & Food & SUN & Air. & Euro. & Avg. \\
    \midrule
    CLIP$^{\dagger}$
      & 70.73 & 44.09 & 89.07 & 66.21 & 67.54 & 93.91
      & 85.90 & 66.31 & 24.72 & 48.21 & 65.67 \\
    DLAE logit adjustment$^{\dagger}$ (1-view)
      & 70.73 & 45.98 & 90.32 & 67.23 & 69.36 & 91.24
      & 86.22 & 66.85 & 26.13 & 56.96 & 67.10 \\
    HAD-only
      & 71.46 & 46.04 & 90.87 & 67.83 & 72.48 & 92.58
      & 86.38 & 68.80 & 26.82 & 60.69 & 68.39 \\
    DLAE$^{\dagger}$ (64-view)
      & 73.37 & \textbf{49.82} & 90.87 & 69.69 & 73.75 & \textbf{94.65}
      & \textbf{87.17} & 68.70 & 28.23 & 61.52 & 69.78 \\
    \method{}
      & \textbf{74.42} & 49.23 & \textbf{92.07} & \textbf{70.51}
      & \textbf{75.68} & 94.24 & 86.79 & \textbf{70.93}
      & 27.03 & \textbf{65.64} & \textbf{70.66} \\
    \bottomrule
  \end{tabular}
\end{table}

\subsection{Extended non-IID baseline comparison.}
\label{app:extend_noniid}
To evaluate the reasons for the decline of the statistic-based TTA method under non-IID streaming, we compare the additional baselines and logit-only corrections. The CLIP+DLAE variant~\cite{wu2026dlae} is a statistics-based mechanism for logit adjustment (similar to HAD), which serves as an additional baseline.  Table~\ref{tab:noniid-baseline-extended} reports the results. In the Separate setting, BCA, SCA, and CLIP+DLAE~\cite{wu2026dlae} all fall below the original zero-shot CLIP accuracy, whereas CLIP+HAD, PTA, and UTA remain above the zero-shot baseline. This consistent degradation across multiple prediction-statistics-based methods provides evidence of a shared limitation under strongly class-concentrated non-IID streams.

\begin{table*}[t]
  
  \caption{{Results on extended non-IID baseline comparison. For a fair comparison, we adopt the prompt templates described in the original CLIP~\citep{radford2021clip} and all methods use the same data augmentation, where $\dagger$ denotes results reproduced using the officially released code.}}
  \label{tab:noniid-baseline-extended}
  \centering
  \fontsize{7.2}{8.2}\selectfont
  \setlength{\tabcolsep}{2.7pt}
  \renewcommand{\arraystretch}{1.02}
  \begin{tabular}{@{}cl*{12}{c}@{}}
    \toprule
    Scenario & Method & ImageNet & Flowers & DTD & Pets & Cars & UCF & Cal. & Food & SUN & Air. & Euro. & Avg. \\
    \midrule
    \multirow{7}{*}{\textit{Low} ($\gamma=0.1$)}
      & CLIP$^{\dagger}$ & 66.75 & 70.73  & 43.44  & 89.10  & 65.58  & 67.49  & 93.31  & 85.91  & 62.55  & 24.78  & 48.38 & 65.27 \\
      & BCA$^{\dagger}$ & 66.95 & 70.49  & 43.78  & 88.78  & 65.47  & 67.84  & 93.03  & 85.92  & 63.08  & 25.05  & 48.64 & 65.37 \\
      & SCA$^{\dagger}$ & 68.95 & 72.69  & 46.20  & 88.97  & 66.75  & 69.91  & 90.47  & 85.79  & 67.01  & 24.78  & 51.45 & 66.63 \\
      & CLIP+DLAE$^{\dagger}$ & 66.78 & 70.37  & 43.85  & 88.95  & 66.08  & 68.60  & 92.97  & 85.77  & 63.30  & 25.36  & 48.25 & 65.48 \\
      & CLIP+HAD  & 68.43 & 71.59  & 44.95  & 89.73  & 66.86  & 69.39  & 92.85  & 86.13  & 65.29  & 25.50  & 53.66 & 66.76 \\
      & PTA$^{\dagger}$ & 68.07 & 72.67  & 44.21  & 90.46  & 67.58  & 71.08  & 93.42  & 86.18  & 66.03  & 22.17  & 58.34 & 67.29 \\
      & \textbf{UTA} & \textbf{70.22} & \textbf{74.11}  & \textbf{47.40}  & \textbf{91.40}  & \textbf{69.05}  & \textbf{72.06}  & \textbf{93.51}  & \textbf{86.29}  & \textbf{68.44}  & \textbf{25.61}  & \textbf{60.38} & \textbf{68.95} \\
    \midrule
    \multirow{7}{*}{\textit{Medium} ($\gamma=0.01$)}
      & CLIP$^{\dagger}$ & 66.75 & 70.73  & 43.44  & 89.10  & 65.58  & 67.49  & 93.31  & \textbf{85.91}  & 62.55  & 24.78  & 48.38 & 65.27 \\
      & BCA$^{\dagger}$ & 66.86 & 70.41  & 43.82  & 88.59  & 64.96  & 67.68  & 93.01  & 85.80  & 62.99  & 24.57  & 48.48 & 65.20 \\
      & SCA$^{\dagger}$ & 68.03 & 71.67  & 44.93  & 87.88  & 65.41  & 67.95  & 87.99  & 85.16  & 65.56  & 24.44  & 51.13 & 65.47 \\
      & CLIP+DLAE$^{\dagger}$ & 66.75 & 69.21  & 42.13  & 87.93  & 64.93  & 67.46  & 92.77  & 84.71  & 62.93  & 24.52  & 44.26 & 64.33 \\
      & CLIP+HAD  & 67.89 & 71.16  & 44.01  & 89.06  & 66.20  & 68.82  & 92.93  & 85.51  & 64.41  & \textbf{25.24}  & 51.73 & 66.09 \\
      & PTA$^{\dagger}$ & 68.22 & 72.77  & 44.32  & 90.07  & 67.39  & 70.38  & \textbf{93.37}  & 85.56  & 65.97  & 22.20  & 54.49 & 66.79 \\
      & \textbf{UTA} & \textbf{69.50} & \textbf{74.14}  & \textbf{46.08}  & \textbf{90.86}  & \textbf{68.52}  & \textbf{71.16}  & 93.19  & 85.36  & \textbf{67.31}  & 25.22  & \textbf{55.60} & \textbf{67.90} \\
    \midrule
    \multirow{7}{*}{\textit{High} ($\gamma=0.001$)}
      & CLIP$^{\dagger}$ & 66.75 & 70.73  & 43.44  & 89.10  & 65.58  & 67.49  & \textbf{93.31}  & \textbf{85.91}  & 62.55  & 24.78  & 48.38 & 65.27 \\
      & BCA$^{\dagger}$ & 66.60 & 70.55  & 43.91  & 88.57  & 64.49  & 67.38  & 92.96  & 85.72  & 62.94  & 24.49  & 48.50 & 65.10 \\
      & SCA$^{\dagger}$ & 66.71 & 71.28  & 44.90  & 87.37  & 64.39  & 66.79  & 86.61  & 84.91  & 63.95  & 24.18  & 51.31 & 64.76 \\
      & CLIP+DLAE$^{\dagger}$ & 66.71 & 69.23  & 41.66  & 87.49  & 64.36  & 66.71  & 92.77  & 83.92  & 62.49  & 23.99  & 43.63 & 63.91 \\
      & CLIP+HAD  & 67.29 & 71.30  & 43.86  & 88.93  & 65.93  & 68.29  & 93.03  & 85.36  & 63.90  & \textbf{25.12}  & 51.64 & 65.88 \\
      & PTA$^{\dagger}$ & 68.28 & 73.26  & 44.59  & 89.63  & 66.92  & 69.77  & 93.16  & 85.11  & 65.65  & 22.61  & 54.22 & 66.65 \\
      & \textbf{UTA} & \textbf{68.76} & \textbf{74.40}  & \textbf{45.93}  & \textbf{91.00}  & \textbf{68.21}  & \textbf{70.65}  & 93.18  & 84.85  & \textbf{66.57}  & \textbf{25.12}  & \textbf{55.28} & \textbf{67.63} \\
    \midrule
    \multirow{7}{*}{\textit{Separate}}
      & CLIP$^{\dagger}$ & 66.75 & 70.73  & 43.44  & 89.10  & 65.58  & 67.49  & 93.31  & \textbf{85.91}  & 62.55  & 24.78  & 48.38 & 65.27 \\
      & BCA$^{\dagger}$ & 66.47 & 70.46  & 43.90  & 88.48  & 64.43  & 67.31  & 93.07  & 85.71  & 62.91  & 24.44  & 48.16 & 65.03 \\
      & SCA$^{\dagger}$ & 66.08 & 70.29  & 44.44  & 87.19  & 64.10  & 66.92  & 87.81  & 84.87  & 63.60  & 24.30  & 47.28 & 64.26 \\
      & CLIP+DLAE$^{\dagger}$ & 66.68 & 68.90  & 41.46  & 87.43  & 63.76  & 66.54  & 92.95  & 83.82  & 62.38  & 23.76  & 40.99 & 63.51 \\
      & CLIP+HAD  & 67.10 & 71.11  & 44.09  & 88.73  & 65.63  & 68.26  & 93.02  & 85.22  & 63.73  & 25.26  & 49.31 & 65.59 \\
      & PTA$^{\dagger}$ & 68.23 & 72.66  & 45.05  & 89.37  & 66.97  & 70.04  & \textbf{93.51}  & 84.96  & 65.49  & 22.50  & \textbf{50.89} & 66.33 \\
      & \textbf{UTA} & \textbf{68.60} & \textbf{74.37}  & \textbf{46.22}  & \textbf{90.61}  & \textbf{68.24}  & \textbf{70.82}  & 93.30  & 83.42  & \textbf{66.31}  & \textbf{25.44}  & 50.72 & \textbf{67.22} \\
    \bottomrule
  \end{tabular}\end{table*}
}
\end{document}